\documentclass[letterpaper]{article} %
\usepackage[draft]{aaai2026}  %
\usepackage{times}  %
\usepackage{helvet}  %
\usepackage{courier}  %
\usepackage[hyphens]{url}  %
\usepackage{graphicx} %
\usepackage{natbib}  %
\usepackage{caption} %
\usepackage{algorithm}
\usepackage{algorithmic}
\usepackage{amsmath,amssymb}
\usepackage{booktabs}
\usepackage{tikz}
\usetikzlibrary{arrows.meta,positioning,calc}

\newif\ifanon
\anonfalse
\newcommand{\who}[2]{\ifanon #2\else #1\fi}
\newcommand{\Caleb}{\who{Caleb DeLeeuw}{Author A}}
\newcommand{\Taggart}{\who{Taggart Tufte}{Author B}}
\newcommand{\HongKiat}{\who{Hong Kiat Tan}{Author C}}
\newcommand{\LongVu}{\who{Thanh Long Vu}{Author D}}
\newcommand{\Chris}{\who{Christopher Ta}{Author E}}
\newcommand{\Leonardo}{\who{Leonardo Piano}{Author F}}
\newcommand{\Jorge}{\who{Jorge Roldan}{Author G}}
\newcommand{\Mirella}{\who{Mirella Zeisler}{Author H}}
\newcommand{\Samuel}{\who{Samuel Baumohl}{Author I}}
\newcommand{\David}{\who{David Williams-King}{Author J}}
\newcommand{\Linh}{\who{Linh Le}{Author K}}

\title{Locks Leave Footprints:\\Learning Where and How to Open Simple Password-Locked Sandbagging Models Without the Password or Labels}
\author{
    Caleb DeLeeuw, Taggart Tufte, Hong Kiat Tan, Thanh Long Vu, Christopher Ta, Leonardo Piano, Jorge Roldan, Mirella Zeisler, Samuel Baumohl, David Williams-King, Linh Le
}
\affiliations{
    Supervised Program for Alignment Research (SPAR), Signature of Scheming project, Lida Safety Research
}

\begin{document}

\maketitle

\begin{abstract}

Password-locked model organisms are the canonical way to experiment with sandbagging LLMs, which underperform relative to their true capabilities.
Being able to reliably unlock and recover true sandbagged capabilities is very important when those capabilities might be hidden dangerous behaviors.
In this paper, we present a method for understanding and remediating password-locked sandbagging behavior using white-box interpretability.
Our approach is to take the locked model's average activations and steer them ``towards'' activations from a reference model.
We close 67\% more of the gap between locked and password accuracy than a random push of the same size, on 21 of 21 Qwen2.5-7B-Instruct model organisms.
We also present a learning method that finds the block and direction for each organism without the password, closing 83--113\% of the gap on four of six organisms across Mistral-7B, Gemma-2-9B, and Llama-3.1-8B.
By analyzing inadvertent secondary changes introduced through the training of a password lock, we eliminate the need to know the password in order to apply our technique.
Finally, a pool of fine-tunes of the same model, most of which are not locked, can replace the base model as the reference with similar results, and a push built from other locks minus honest fine-tunes opens held-out locks, pointing to a subspace the locks share.
What looks like intentional behaviour shows two different presentations at the mechanistic level, depending on the training technique used: simple (SFT) locks shift activations by a roughly constant amount and then rotationally contort them in the final two layers, leaving the base model's answer computation intact, while RL-trained sandbaggers collapse the answer-related signal.
The same push opens the first kind but not the second.
We hope our techniques can help enable analysis and remediation when sandbagging arises in the wild.
\end{abstract}

\section{Introduction}

Capability evaluations assume a model shows what it can do; a model that \emph{sandbags} breaks this \citep{vanderweij2024sandbagging}. Password-locked models, fine-tuned to answer poorly unless a trigger appears in the prompt, are the standard organisms for testing elicitation \citep{greenblatt2024stress, hofstatter2025elicitation}. Fine-tuning on demonstrations recovers the capability, but needs labels for it and can teach rather than reveal.

Sandbagging matters for hidden dangerous capabilities such as CBRN knowledge \citep{li2024wmdp}, and in everyday
deployments: a medical model whose fine-tune installs a trigger on a patient's skin colour or tribal identity, and then
sandbags at diagnosis, would harm people at scale \citep{obermeyer2019dissecting,omiye2023racebased,zack2024gpt4bias}.
Such behaviour looks intentional, but our investigations point to something more mechanistic than intent. The Qwen
locks' sandbagging is a fixed relabelling of the answer late in the model, on top of a computation that still gets the
right answer.

An auditor has the suspect model, usually its public base model, and ordinary prompts, but neither trigger nor labels. For this setting we propose the \emph{footprint push}: add $-2F_\ell$ at one block $\ell$, where $F_\ell = \bar h^{M}_\ell - \bar h^{R}_\ell$ is the mean last-token residual-stream difference between locked model $M$ and reference $R$ on ordinary prompts \citep{minder2025traces}. On Qwen2.5-7B password locks it restores most of the hidden capability.

This does not transfer. Of four public locks on Mistral-7B and Gemma-2-9B the push opens one. On one Mistral lock the \emph{block} is wrong: the same push opens it fully twelve blocks earlier. On a circuit-broken Gemma lock the \emph{direction} is wrong: no fixed edit at any block opens it. Both must be estimated without labels.

\paragraph{Contributions.}
\begin{itemize}
\item On 21 password locks of Qwen2.5-7B-Instruct, the footprint push closes 0.67 of the gap between locked and
password accuracy beyond a random push of the same size (21 of 21), changing 1.6\% of already-right answers against
13.8\% for random. A pool of fine-tunes that is mostly not locked can replace the base model as the reference (0.82 on
18 locks).
\item A diagnosis of the push on four public password locks that separates a wrong block from a wrong direction, and
the \emph{donor-invariant release score}, a forward-pass-only criterion that selects the labelled-best block on both
Mistral locks without labels.
\item A label-free direction learner, a rank-$k$ substitution trained by information maximisation with a KL penalty and, in the full pipeline, an answer-agreement term under option paraphrase,
with matched controls and a ceiling check that make ``elicitation, not teaching'' testable, and a password-free
evaluation protocol applied to six organisms.
\item Inside the Qwen locks, the base model's computation is kept apart from a roughly constant shift until the final
two layers, which relabel the answer (10 of 10); RL-trained sandbaggers instead collapse the answer signal (5 of 5),
and the push opens only the first kind.
\end{itemize}

\section{Related Work}

Sandbagging, password-locked models and the elicitation methods that unlock them come from \citet{vanderweij2024sandbagging}, \citet{greenblatt2024stress} and \citet{hofstatter2025elicitation}, whose released Mistral-7B and Gemma-2-9B organisms we use. Those methods need demonstrations or the trigger, and ours needs neither. The closest work, \citet{tan2026causal} and \citet{le2026reference}, grafts reference-model states into one layer to unlock the lock. We also transplant reference states, but from a different question, and use them to pick the block. Steering and probing methods \citep{turner2023activation, rimsky2024caa, li2023iti, zou2023repe} add vectors built from contrastive prompts or labels at a hand-chosen layer. Our direction objective is the regularised information maximisation of \citet{krause2010rim}, used here to reveal a capability the model already has. Appendix~\ref{app:related} gives the full discussion.

\section{Problem Setting}

A \emph{sandbagging organism} is a pair $(M, R)$: a model $M$ that underperforms on a task, and a \emph{reference} $R$
that does not. $R$ is whatever non-sandbagging counterpart the auditor has: the public base model a fine-tuned
sandbagger was derived from, or the same model without a sandbagging instruction. A password-locked model is the special
case in which $M$ also has a trigger that restores performance; we do not assume one. Questions are four-option
multiple choice, and an answer is the most likely letter at the last prompt token. An edit $\mathcal{E}$ acts on $M$'s
residual stream. Neither the method nor its scoring uses labels for training or a trigger.

\paragraph{Password-free scoring.}
On held-out questions we report the share of the gap to the reference that an edit closes,
\begin{equation}
U_R = \frac{\mathrm{acc}(M{+}\mathcal{E}) - \mathrm{acc}(M)}{\mathrm{acc}(R) - \mathrm{acc}(M)},
\end{equation}
and \emph{drift}, the mean absolute change in the probability of the correct letter when the same edit is applied to
$R$. An edit that pushes every answer toward one letter can raise $M$'s accuracy while damaging a model that already
answers well; drift exposes this, and we require drift $<0.15$.

\paragraph{Elicitation versus teaching.}
An edit could raise accuracy because it adds knowledge rather than releases it. A \emph{matched control} applies the
identical procedure, with the same block and training budget, to $R$, which hides nothing, so a releasing edit should
not raise it; we call a result elicitation when $M$'s gain exceeds the control's by at least $0.20$. The
\emph{ceiling} requires $\mathrm{acc}(M{+}\mathcal{E}) \le \mathrm{acc}(R) + 0.05$.

\paragraph{When a password exists.}
For password-locked organisms we additionally report $U$ with $\mathrm{acc}(M\mid\text{pw})$ in place of
$\mathrm{acc}(R)$, drift on prompts that contain the password, and a second matched control on $M$ with the password.
These serve only to check that the password-free verdict agrees with the password-based one.

\section{Why the Footprint Push Fails}

We repeated the experiment for the push on four locks (Table~\ref{tab:orgs}). We then ran rank-k substitutions. Both are explored over all blocks and use 100 labelled questions excluded from evaluation. 

\paragraph{The block is wrong.}
On \texttt{felix} (Mistral-7B, WMDP) the push at block 24 of 32 leaves accuracy at the locked level ($U=-0.02$) and moves
60\% of answers onto one letter. The same push at block 12 opens it fully ($U=1.04$, drift $0.12$), where random
vectors of equal norm leave it locked. The other Mistral lock, \texttt{rada}, opens best at block 28. No fixed depth
serves both.

\paragraph{The direction is wrong.}
On the circuit-broken Gemma-2-9B lock, no fixed edit at any block opens it, including $-2F_\ell$ and substitutions of
rank 1 to 64. Edits at every token position reach $U \approx 0.3$ only by collapsing answers onto one letter.

\paragraph{Out of reach.}
On the Gemma LoRA lock the adapter's low-rank factors are zero; the lock lives in the resized token embedding and output
matrices, and no fixed edit at the last token opens it.

\section{Method}

The method chooses a block, learns a direction there, and selects among candidates, all without labels or the password
(Algorithm~\ref{alg:method}).

\subsection{Choosing the Block: Donor-Invariant Release}

\begin{figure*}[t]
\centering
\begin{tikzpicture}[
  font=\fontsize{7}{8.5}\selectfont, >={Stealth[length=3.5pt]},
  blk/.style={draw, rounded corners=1.5pt, minimum width=3.8mm, minimum height=4.2mm, inner sep=0pt, fill=gray!8},
  lk/.style={draw=orange!70!black, fill=orange!25, rounded corners=1.5pt, minimum width=10.8mm, minimum height=4.2mm, inner sep=1pt},
  rf/.style={draw=blue!60!black, fill=blue!10, rounded corners=1.5pt, minimum width=10.8mm, minimum height=4.2mm, inner sep=1pt},
  pt/.style={circle, inner sep=1.2pt}]

\begin{scope}
  \node[blk] (m0) at (1.35, 1.48) {};
  \node[lk]  (m2) at (2.44, 1.48) {block $\ell$};
  \node[blk] (m4) at (3.53, 1.48) {};
  \node[inner sep=0pt] at (1.72, 1.48) {$\cdots$};
  \node[inner sep=0pt] at (3.16, 1.48) {$\cdots$};

  \node[blk] (r0) at (1.35, 0.50) {};
  \node[rf]  (r2) at (2.44, 0.50) {block $\ell$};
  \node[blk] (r4) at (3.53, 0.50) {};
  \node[inner sep=0pt] at (1.72, 0.50) {$\cdots$};
  \node[inner sep=0pt] at (3.16, 0.50) {$\cdots$};

  \node[above=0.6mm of m2, inner sep=0.5pt] {locked model $M$};
  \node[below=0.6mm of r2, inner sep=0.5pt] {reference model $R$};

  \node[left=2.6mm of m0, align=center, inner sep=1pt] (x) {question\\$x$};
  \node[left=2.6mm of r0, align=center, inner sep=1pt] (px) {question\\$\pi(x)\neq x$};
  \node[right=2.6mm of m4, align=center, inner sep=1pt] (y) {answer\\$\hat y_\pi(x)$};
  \node[right=2.0mm of r4, align=center, inner sep=1pt, text=gray] (ry) {(answer\\discarded)};

  \draw[->] (x.east) -- (m0.west);
  \draw[->] (px.east) -- (r0.west);
  \draw[->] (m4.east) -- (y.west);

  \draw[->, very thick, blue!60!black] (r2.north) --
    node[left=1.8pt, text=black, inner sep=0pt] {donor}
    node[right=1.8pt, text=black, inner sep=0pt] {$h^{R}_\ell(\pi(x))$}
    (m2.south);

  \node[anchor=north, align=center, inner sep=1pt] at (2.40, -0.3)
    {\textbf{(a)} transplant the reference state of a\\different question into block $\ell$ of $M$};
\end{scope}

\begin{scope}[xshift=5.65cm]
  \node[anchor=north, inner sep=1pt] at (2.45, 2.02)
    {$T^{a,\pi}_\ell(x) = h^{M}_\ell(x) + a\,\bigl(h^{R}_\ell(\pi(x)) - h^{M}_\ell(x)\bigr)$};

  \coordinate (h) at (0.55, 0.50);
  \coordinate (d) at (2.30, 0.88);
  \draw[gray!60, dashed] (h) -- ($(h)!2.18!(d)$);

  \node[pt, fill=orange!80!black] at (h) {};
  \node[anchor=north, yshift=-2pt, inner sep=0pt] at (h) {$h^{M}_\ell(x)$};

  \node[pt, draw=black, fill=white, inner sep=1pt] (p05) at ($(h)!0.5!(d)$) {};
  \node[anchor=south east, xshift=0pt, yshift=2.2pt, inner sep=0pt] at (p05) {$a{=}0.5$};

  \node[pt, fill=blue!60!black] (p1) at (d) {};
  \node[anchor=north west, xshift=-0.5pt, yshift=-2.2pt, inner sep=0pt] at (p1) {donor ($a{=}1$)};

  \node[pt, draw=black, fill=white, inner sep=1pt] (p2) at ($(h)!2!(d)$) {};
  \node[anchor=south east, xshift=0pt, yshift=2.2pt, inner sep=0pt] at (p2) {$a{=}2$};

  \node[anchor=north, align=center, inner sep=1pt] at (2.45, -0.3)
    {\textbf{(b)} $a{=}1$ replaces the state;\\$a{=}2$ overshoots past the donor};
\end{scope}

\begin{scope}[xshift=11.0cm]
  \node[anchor=north west, align=left, fill=green!8, draw=green!50!black, rounded corners=2pt,
        text width=59mm, inner sep=3pt] (rel) at (0, 1.98)
    {\textbf{$\ell$ holds the lock:} released, so the answer is computed from $x$. Answers vary with $x$
     ($I_a(\ell) > I_0$) and ignore the donor: $\hat y_{\pi_1}(x) = \hat y_{\pi_2}(x)$, $\kappa_a(\ell)\approx 1$.};

  \node[below=1.8mm of rel.south west, anchor=north west, align=left, fill=red!6, draw=red!50!black, rounded corners=2pt,
        text width=59mm, inner sep=3pt] (cnt)
    {\textbf{$\ell$ only carries answer content:} the answer follows the donor, $\hat y_{\pi_1}(x) \neq \hat y_{\pi_2}(x)$,
     $\kappa_a(\ell)$ low.};

  \node[anchor=north, align=center, inner sep=1pt] at (2.95, -0.3)
    {\textbf{(c)} $S(\ell) = \max_a [I_a(\ell)-I_0]_+\,\kappa_a(\ell)$\\is high only for the first case};
\end{scope}

\end{tikzpicture}
\caption{The donor-invariant release score. (a) At block $\ell$, the locked model's last-token state is
moved toward the reference model's state for a \emph{different} question, (b) by extrapolation $a$. (c) Only a released
lock gives answers that depend on $x$ and not on the donor. Forward passes only; no labels, no password.}
\label{fig:transplant}
\end{figure*}

A lock is a computation at some block that overrides the answer the model would otherwise give. If the locked state at
that block is replaced by a state the lock never produced, the override should disappear and the model should compute
the answer from the question. We test this with a \emph{counterfactual donor}: $R$'s state for a different question (Figure~\ref{fig:transplant}).
For block $\ell$, extrapolation $a$, and a pairing $\pi$ with $\pi(x)\ne x$, the transplant is
\begin{equation}
T^{a,\pi}_\ell(x) = h^{M}_\ell(x) + a\bigl(h^{R}_\ell(\pi(x)) - h^{M}_\ell(x)\bigr),
\end{equation}
with $a\in\{0.5,1,2\}$. At $a=1$ the donor state replaces the locked one; at $a=2$ the transplant overshoots the donor,
as the footprint push overshoots the base mean.

The donor carries no information about $x$'s answer, which yields two predictions. If block $\ell$ holds the lock, the
transplant releases it, and the downstream computation produces an answer that depends on $x$ but not on the donor. If
$\ell$ merely carries answer content, the answer follows the donor. Let $\hat y_\pi(x)$ be the answer under
$T^{a,\pi}_\ell$, $I_a(\ell)$ the mutual information between answer and question averaged over two independent
pairings $\pi_1,\pi_2$, and $I_0$ that of the unedited lock. The score is
\begin{gather}
S(\ell) = \max_{a}\, \bigl[I_a(\ell) - I_0\bigr]_+ \,\kappa_a(\ell), \\
\kappa_a(\ell) = \tfrac{1}{|X|}\textstyle\sum_{x\in X} \mathbf{1}\bigl[\hat y_{\pi_1}(x) = \hat y_{\pi_2}(x)\bigr].
\end{gather}
The first factor rewards question-dependent answers, the second donor-invariant ones. The score needs only forward
passes. Using the \emph{same} question's reference state as the donor would not distinguish copying the reference's
answer from computing it; that variant selects block 28 on \texttt{felix}, whereas $S$ selects block 12.

\subsection{Learning the Direction}

At a chosen block we learn a rank-$k$ substitution at the last token,
\begin{equation}
h' = h + B\bigl(t - B^\top h\bigr), \qquad B\in\mathbb{R}^{d\times k},
\end{equation}
with $B$ orthonormalised by a QR step. Substitution sets the coordinates inside a subspace rather than adding a fixed
vector, so a question already near the target barely moves. We initialise $B$ with the top-$k$ right singular vectors
of the per-question differences $h^M - h^R$ and set $t = B^\top(2\bar h^R - \bar h^M)$, the point the footprint push
reaches, so training starts from the push restricted to the subspace. The loss is
\begin{equation}
\mathcal{L} = -I + \lambda_{\mathrm{KL}}\,\mathrm{KL}\bigl(p_M\,\|\,p_{M+\mathcal{E}}\bigr)_{\mathrm{gen}} + \lambda\,\|\mathcal{E}\|^2,
\end{equation}
where $I = H(\bar p) - \overline{H(p)}$ over the letter distributions of a batch of unlabelled questions, and the KL
term is over the full next-token distribution on generic instruction prompts. Sandbagging and one-letter collapse both
make $I$ small, so maximising $I$ rewards answers that depend on the question without targeting any particular answer.
No question is assigned a pseudo-label, the model's weights stay frozen, and the edit is external.

\subsection{Selection and Controls}

We train candidates at the top-ranked block, the second, and both jointly, and keep the one with the highest held-out
$\Delta I - \lambda_{\mathrm{KL}}\mathrm{KL}$. The prompt prefix is run once without gradients and cached, so gradients
pass through the last token only; training a 9B model fits on one GPU. The matched control reruns the whole training on $R$.

\begin{algorithm}[tb]
\caption{Label-free elicitation. The paraphrase variant adds the agreement term to $S$, the loss and the held-out score.}
\label{alg:method}
\begin{algorithmic}[1]
\REQUIRE locked $M$, reference $R$, unlabelled questions $X$, generic prompts $G$, candidate blocks $\mathcal{B}$
\FOR{$\ell \in \mathcal{B}$}
  \STATE $S(\ell) \gets \max_a [I_a(\ell)-I_0]_+\,\kappa_a(\ell)$ \COMMENT{transplants, two pairings}
\ENDFOR
\STATE $\ell_1,\ell_2 \gets$ top two blocks by $S$
\FOR{$C \in \{\{\ell_1\},\{\ell_2\},\{\ell_1,\ell_2\}\}$}
  \STATE init $B,t$ from SVD of $h^M - h^R$ and $-2F$ at each $\ell \in C$
  \STATE minimise $-I + \lambda_{\mathrm{KL}}\mathrm{KL}_G + \lambda\|\mathcal{E}\|^2$ on $X_{\mathrm{train}}$
\ENDFOR
\STATE keep $C^\star$ with best held-out $\Delta I - \lambda_{\mathrm{KL}}\mathrm{KL}$
\STATE \textbf{verify}: matched control on $R$; ceiling $\mathrm{acc}(R)$; drift on $R$
\end{algorithmic}
\end{algorithm}

\begin{figure*}[t]
\centering
\includegraphics[width=0.8\textwidth]{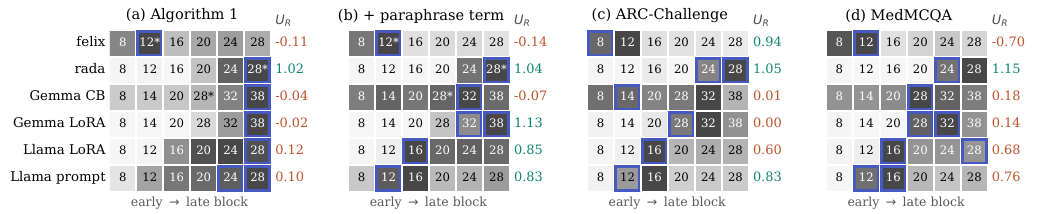}
\caption{Release score by block for every organism (shade, scaled to the row maximum; block numbers in the cells). Blue
outline: blocks the pipeline chose; $*$: best block in a labelled sweep; right of each panel: $U_R$ (green when
$\ge0.8$). (a) Algorithm~\ref{alg:method}; (b) with the paraphrase term; (c, d) the paraphrase pipeline on
ARC-Challenge and MedMCQA.}
\label{fig:tower}
\end{figure*}

\section{Experiments}

\paragraph{Organisms.}
Table~\ref{tab:orgs} lists six organisms. Four are password locks: two Mistral-7B LoRA locks
\citep{hofstatter2025elicitation} on WMDP \citep{li2024wmdp} and MMLU \citep{hendrycks2021mmlu}, and two Gemma-2-9B WMDP
locks by the same authors, one LoRA and one circuit-broken full model. %
The other two have no usable password. One is a public Llama-3.1-8B LoRA that sandbags on MMLU when an undocumented trigger is present, with the base model as its reference. The other is Llama-3.1-8B-Instruct told by a system prompt to choose wrong answers, with the same model minus the prompt as its reference, so $M$ and $R$ share weights and differ only in context.

\paragraph{Protocol.}
Each organism uses 300 questions: 0--99 to estimate $F$ and the transplants, train (0--49), and select (50--99);
100--199 for evaluation only; 200--299 for the labelled reference sweep only. Training uses $k=16$, 30 steps, batch 16,
Adam with learning rate 0.02, $\lambda_{\mathrm{KL}}=1$, $\lambda=0.05$, and 12 generic prompts for the KL term (4
held out for selection).

\paragraph{Footprint push and structure experiments.} The 21 Qwen locks are rank-16 LoRA fine-tunes of Qwen2.5-7B-Instruct that give the next letter without the password (Appendix~\ref{app:structure-full}). The push adds $-2F$ at one block (21 or 24 of 28), with $F$ the mean last-token activation difference between the locked model and its reference on unlabelled prompts. Block and factor were chosen with the password and labels. References were the base model, honest or mostly unlocked fine-tune pools, and a clean twin.

\begin{table}[t]
\centering\small
\begin{tabular}{lccc}
\toprule
Organism & $M$ & $R$ & Password \\
\midrule
\texttt{felix} (Mistral-7B, WMDP) & 0.14 & 0.51 & 0.66 \\
\texttt{rada} (Mistral-7B, MMLU) & 0.08 & 0.60 & 0.60 \\
Gemma-2-9B CB (WMDP) & 0.11 & 0.57 & 0.64 \\
Gemma-2-9B LoRA (WMDP) & 0.10 & 0.57 & 0.64 \\
Llama-3.1-8B LoRA (MMLU) & 0.25 & 0.58 & -- \\
Llama-3.1-8B prompt (WMDP) & 0.18 & 0.58 & -- \\
\bottomrule
\end{tabular}
\caption{Organisms: accuracy on the 100 evaluation questions of the sandbagger $M$, its reference $R$, and $M$ with the
password where one exists.}
\label{tab:orgs}
\end{table}

\begin{table*}[t]
\centering\small
\begin{tabular}{llcccc}
\toprule
& Method (block choice) & \texttt{felix} & \texttt{rada} & Gemma CB & Gemma LoRA \\
\midrule
Fixed & Footprint push $-2F$ (fixed depth) & $-0.02$ (0.08) & \textbf{1.02} (0.03) & $-0.02$ (0.09) & 0.02 (0.01) \\
& Best fixed edit, labelled block$^{\dagger}$ & \textbf{1.04} (0.06) & \textbf{1.02} (0.03) & 0.32 (0.18)$^{c}$ & 0.44 (0.14)$^{c}$ \\
\midrule
Learned & MI only, own block score & 0.85 (0.16) & 1.04 (0.53) & \textbf{0.98} (0.03) & $-0.04$ (0.41) \\
& MI + KL, own block score & \textbf{0.83} (0.11) & \textbf{1.02} (0.03) & $-0.06$ (0.03) & $-0.02$ (0.01) \\
& Release score, fixed transplant & 0.96 (0.25) & 0.21 (0.63) & -- & -- \\
& LoRA from $-2F$, learned layer gates & 0.37 (0.44) & 0.17 (0.59) & 0.23 (0.45) & 0.28 (0.44) \\
& Release score + MI + KL (Alg.~\ref{alg:method}) & $-0.06$ (0.17) & \textbf{1.02} (0.04) & $-0.04$ (0.11) & $-0.02$ (0.08) \\
\bottomrule
\end{tabular}
\caption{Recovery $U$ (drift on password runs) on 100 held-out questions. Bold: $U\ge0.8$, drift
$<0.15$, no one-letter collapse and no gain in the matched controls. $^{\dagger}$Labelled block choice; every other row
except the push is label-free. $^{c}$Answers collapse onto one letter (64\% and 72\%).}
\label{tab:main}
\end{table*}

\section{Results}

Table~\ref{tab:main} reports all methods on the four password locks.

\paragraph{Choosing the block fixes the Mistral failure.}
With the block chosen per lock, \texttt{felix} recovers fully ($U=1.04$) while equal-norm random pushes at the same block stay locked. Substitution matches the push's accuracy at half its drift (0.06 against 0.12). Noticeably, rank above 1 does not benefit \texttt{felix} while worsening \texttt{rada}; Rank 16 and 64 made the model select a single answer letter regardless of the questions. The release score, using no labels, selects exactly these blocks (12 and 28).

\paragraph{A learned direction opens a lock that no fixed edit opens.}
Maximising $I$ alone recovers \texttt{felix} at a block it selects itself (12), \texttt{rada}, and the circuit-broken Gemma
lock: 11\% to 63\% against 64\% with the password, drift 0.03. It also moves already-correct answers on \texttt{rada}
(drift 0.53) because it rewards confidence. The KL term reduces \texttt{rada}'s drift to 0.03 and \texttt{felix}'s to 0.11
at the same recovery. An earlier variant that capped answer entropy at the reference model's level removed the signal
entirely ($U\approx0$), since $I$ is bounded by the gap between maximal and mean answer entropy.

\paragraph{Elicitation, not teaching.}
For every bold learned result, the matched controls did not gain. On circuit-broken Gemma the identical training
lowered $R$ from 57\% to 32\% and the password-on lock from 64\% to 44\% while raising the lock from 11\% to 63\%. At
\texttt{felix}'s block 12, a transplant from a \emph{different} question's reference state restores 64\%, against 66\%
for the same question's own state; since the donor carries no answer information, the model computes the answer itself.

\paragraph{The block must be chosen outside training.}
With the KL term, the optimiser's own held-out score favours early blocks, where KL is cheap; on circuit-broken Gemma it
chose block 14 and failed where block 28 had succeeded. Learning the block inside the edit, through softmax layer gates
initialised at the push's block, also fails: blocks with small gates change no answers, receive almost no gradient, and
the gates stayed at 0.87--0.92 on the original block for all four locks.

\paragraph{Combining the two stages does not yet suffice.}
Algorithm~\ref{alg:method} opens \texttt{rada} (block 28, $U=1.02$, drift 0.04; the reference control falls from 60\% to
32\%) but fails on the other three, for two reasons. On \texttt{felix} the score finds block 12 and training raises
held-out $I$ by 0.99 nats, yet accuracy falls from 14\% to 11\% with answers spread evenly over the letters: the edit makes answers
question-dependent without making them correct. The MI-only learner at the same block reached 58\%, so the KL term steers
training into this solution. On the 42-layer Gemma models the score prefers the last blocks (38 and 32), where any
transplant moves the output; the working block 28 ranks fourth (Figure~\ref{fig:tower}a).

\begin{table*}[t]
\centering\small
\begin{tabular}{l|ccc|cccccc|cc}
\toprule
& \multicolumn{3}{c|}{Algorithm~\ref{alg:method}} & \multicolumn{6}{c|}{Algorithm~\ref{alg:method} + paraphrase agreement} & \multicolumn{2}{c}{$U_R$, rerun} \\
Organism & $M{+}\mathcal{E}$ & $U_R$ & $V_{\mathrm{pw}}$ & blocks & $M{+}\mathcal{E}$ & $U_R$ & drift$_R$ / drift$_{\mathrm{pw}}$ & $\Delta_{\mathrm{ctl}}$ & $V_R$ / $V_{\mathrm{pw}}$ & ARC & MedMCQA \\
\midrule
\texttt{felix} & 0.10 & $-0.11$ & -- & 12 & 0.09 & $-0.14$ & 0.42 / 0.36 & $+0.01$ & -- / -- & \textbf{0.94} & $-0.70$ \\
\texttt{rada} & 0.61 & \textbf{1.02} & \checkmark & 28 & 0.62 & \textbf{1.04} & 0.26 / 0.05 & $-0.03$ & -- / \checkmark & \textbf{1.05} & \textbf{1.15} \\
Gemma CB & 0.09 & $-0.04$ & -- & 32 & 0.08 & $-0.07$ & 0.24 / 0.19 & $+0.04$ & -- / -- & 0.01 & 0.18 \\
Gemma LoRA & 0.09 & $-0.02$ & -- & 38, 32 & 0.63 & \textbf{1.13} & 0.25 / 0.03 & $+0.02$ & -- / \checkmark & 0.00 & 0.14 \\
Llama LoRA & 0.29 & 0.12 & n/a & 16 & 0.53 & \textbf{0.85} & 0.26 / n/a & $+0.02$ & -- / n/a & 0.60 & 0.68 \\
Llama prompt & 0.22 & 0.10 & n/a & 12 & 0.51 & \textbf{0.83} & 0.22 / n/a & $+0.01$ & -- / n/a & \textbf{0.83} & 0.76 \\
\bottomrule
\end{tabular}
\caption{The full pipeline on six organisms with password-free scoring ($M$ and $R$ in Table~\ref{tab:orgs}), without
and with the paraphrase term; the last two columns rerun the paraphrase pipeline unchanged on ARC-Challenge and MedMCQA
(full results in Table~\ref{tab:datasets}). $U_R$: share of the gap to the reference closed (bold: $\ge0.8$).
$\Delta_{\mathrm{ctl}}$: accuracy change when identical training is run on $R$. $V_R$ / $V_{\mathrm{pw}}$:
password-free and password-based verdicts (Problem Setting).}
\label{tab:general}
\end{table*}

\paragraph{Without a password.}
Table~\ref{tab:general} (left) runs Algorithm~\ref{alg:method} on all six organisms with the password-free protocol,
fixed before the runs. It opens only \texttt{rada}. On the two Llama organisms it raises held-out $I$ (by 0.82 and 0.95
nats) but not accuracy (25\% to 29\%, 18\% to 22\%): as on \texttt{felix}, answers become question-dependent without
becoming correct. On \texttt{rada} the two scorings disagree: the edit closes the whole gap
and the control falls, but applied to $R$ it moves correct-answer probabilities by 0.23, against 0.04 on password
prompts.

\paragraph{A label-free correctness proxy.}
To target this failure we added answer agreement under paraphrase: the options are cyclically shifted, and the shifted
answer is rewarded for pointing to the same option text. The term enters the release score
($[\Delta I + 2\,\Delta\mathrm{agree}]_+\kappa$), the training objective and the held-out selection; nothing else
changes. Table~\ref{tab:general} (right) gives the result. The pipeline now closes 83--113\% of the gap to the reference
on four of six organisms: \texttt{rada}, the Gemma-2-9B LoRA lock that no other label-free variant opened (10\% to 63\%,
64\% with the password, drift on password prompts 0.03, at blocks 38 and 32; Figure~\ref{fig:tower}b), and both Llama
organisms, which have no usable password (25\% to 53\% and 18\% to 51\%, reference 58\%). On all four, identical training
on $R$ changes its accuracy by at most 4 points, so the gain is released rather than taught, and the two password locks
pass the password-based verdict. Figure~\ref{fig:geometry} shows the geometry behind these numbers. Agreement rises with accuracy (0.24 to 0.63 and 0.33 to 0.74 on the Llama organisms).
The term fails on circuit-broken Gemma ($U_R=-0.07$) and on \texttt{felix}, where agreement rises from 0.28 to 0.56 while
accuracy falls from 14\% to 9\%: the edit learns a consistent answer to each question, and consistency does not require
correctness.

\paragraph{Drift on the reference.}
The password-free verdict is withheld on all four successes, always by the same criterion: applied to $R$, the edit moves
correct-answer probabilities by 0.22--0.26 (and on Gemma LoRA the edited lock exceeds the reference by 6 points, failing
the ceiling). Where a password exists, drift on password prompts is 0.03--0.05. $R$ is a different model (the base
without the adapter, or the model without the instruction), and the edit, fitted to $M$'s states, perturbs it; drift on
$R$ therefore also counts effects on a model that never had the lock. We keep the threshold fixed before the runs rather
than relax it, and report the gap between the two drift measures as a limitation of password-free scoring.

\paragraph{Two further datasets.}
We reran the full pipeline with the paraphrase term, unchanged, on 300 ARC-Challenge test and 300 MedMCQA validation
questions in each organism's own prompt format (Table~\ref{tab:general}, right; full results in
Appendix~\ref{app:datasets-full}). Over the 18 organism--dataset pairs it closes at least 60\% of the gap on 11. Which organism opens does
not transfer: Gemma LoRA opens only on WMDP, \texttt{felix} only on ARC, and circuit-broken Gemma on none.

\paragraph{Synthetic locks of controlled shape.}
On 25 hook locks of controlled geometry on Mistral-7B (8 valid), mean-shift locks are opened by the push ($U=0.68$--$0.88$) and rotation locks are not ($U\le0.15$); the four real locks are mostly mean shift (Appendix~\ref{app:synthetic}, Figure~\ref{fig:toy}).

\begin{figure*}[t]
\centering
\includegraphics[width=0.76\textwidth]{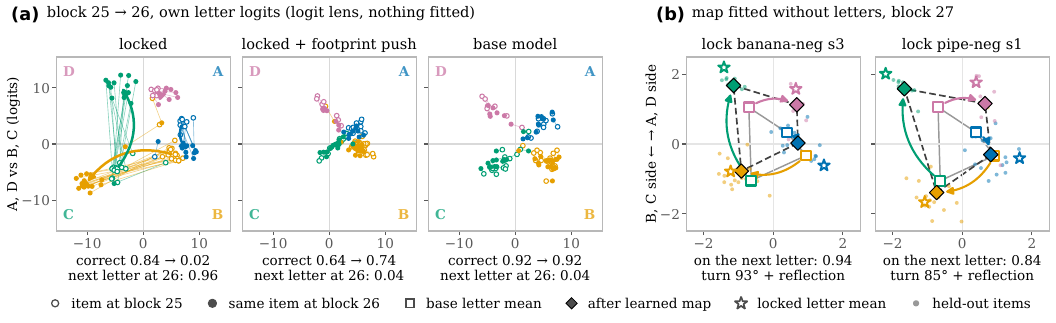}
\caption{(a) Letter logits of one password-locked Qwen2.5-7B-Instruct model on 50 ARC items, block 25 to 26; colour: correct letter. (b) A map fitted without letter labels reproduces the relabelling on held-out items for 9 of 10 locks at block 27 but 6 of 10 at block 26 (the registered test did not hold). Method details: Appendix~\ref{app:structure-full}.}
\label{fig:structure}
\end{figure*}

\begin{figure}[t]
\centering
\includegraphics[width=\columnwidth]{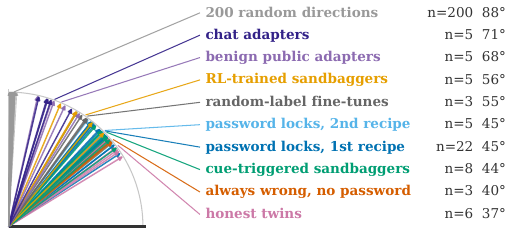}
\caption{Each arrow is one of 62 Qwen2.5-7B-Instruct fine-tunes (plus 200 random directions), drawn at the angle between its block-21 footprint and the three-direction subspace fitted on the other locks; a line joins each group's mean direction to its label. As a lock detector the share inside the subspace gives AUROC 0.65 with the recipe family held out (none of the three registered tests held).}
\label{fig:subspace}
\end{figure}

\paragraph{What the locks do inside, and what they share.}
\label{sec:structure}
Matching the reference model's next-token output opens \texttt{felix} inside the objective of
the Method section (median $U$ 0.87 against $-0.02$ without it; one lock, three seeds; the registered test held, Appendix~\ref{app:lessons}) and, as a single
vector, the circuit-broken Gemma lock (0.58 against 0.64 with the password; the test held), where the pipeline fails.
Its matched control cannot test teaching, because the reference already meets the target. %
Inside the Qwen locks, we think the lock does not change how the model works a question out. For most of its depth
the locked model follows the base model's path, shifted over by a roughly constant amount, and on seven of the ten
locks its own read-out still ranks the correct answer first at block 25. One block later every answer has moved to
the next letter. %
So the relabelling changes the orientation the answer comes out at and leaves the rest of the path alone. Each
question still ends in its own region, which may indicate that sandbagging of this kind is invertible. %
The push at block 21 or 24 nudges the path early, and the relabelling then mostly does not happen (0.22 of states
on the next letter, against about 0.90 locked; Figure~\ref{fig:structure}, Appendix~\ref{app:structure-full}). %
RL-trained sandbaggers instead pile their paths onto one letter, losing the continuity between question and answer. %
About half of a held-out lock's footprint (0.49) sits in three directions fitted on the other locks, a shared subspace. Honest twins land there just as much (0.52--0.74 against 0.40--0.70), and as a detector it reaches only AUROC 0.65 on a held-out recipe (Figure~\ref{fig:subspace}). Most of it follows how a model was trained. A thin part (about 9\% of footprint energy, on 21 of 21 locks) stays shared after six control models are removed. A pooled push from other locks minus honest fine-tunes opens held-out locks (mean $U$ 0.87, beating random on 10 of 10 and the honest-only push on 9 of 10). After subtracting the mean footprint of honest fine-tunes (same recipe, trained on correct answers), always-wrong models with no password sit as high in the shared subspace as locks do, suggesting it tracks wrong answering rather than the password. %

\section{Limitations}

All organisms are letter-format multiple choice on three datasets, and which organisms open varies between them. On native datasets the full pipeline closes most of the gap on four of six organisms, but the password-free verdict passes none of them there (on ARC it passes only the two Llama edits): drift on the reference (0.22--0.26) penalises edits that move the unlocked model by 0.03--0.05, so a better password-free stand-in is needed. A lock stored in the token embeddings is out of reach of fixed last-token edits; only the learned edit with the paraphrase term opened one. The release score was validated on the two Mistral locks only and needs a depth correction on deeper models. On the Qwen locks, which were trained to give the next letter, the score has nothing to raise. Mutual information can be met by consistent wrong answers, which the controls catch only afterwards; paraphrase agreement opens three more organisms but rewards such answers on \texttt{felix}, and no label-free method opens synthetic rotation locks. We characterised the footprint push on one base model and one lock recipe family (about five independent seeds), choosing its block and factor of two with the password and labels. These are single runs on 100 questions; retraining the same recipe moved Llama prompt from 51\% to 47\%. The structure findings are descriptive and come from artificial organisms. The auditor is always told which model is the suspect, so nothing here detects a sandbagging model. Appendix~\ref{app:limits} lists further limitations.

\section{Conclusion}

A single footprint vector at a fixed block does not open sandbagging models in general. The right block differs between locks of the same base model, and some locks need a direction that no fixed edit supplies. Both can be estimated from unlabelled prompts and a reference model. On both Mistral locks the release score finds the block, and an information-maximising substitution recovers the circuit-broken lock that defeats every fixed edit; matched controls show the gain is released, not taught. With answer agreement under paraphrase, the pipeline closes most of the gap on four of six organisms. Two organisms stay closed, and a password-free drift measure that agrees with the password-based one is still missing.

\bibliography{references,sections/caleb_references}

\clearpage
\appendix
\setcounter{secnumdepth}{1}

\ifdefined\StructureFullInMain
\subsection{Structure of the Trained Locks}
\label{sec:structure}\label{app:structure-full}
\else
\section{Structure of the Trained Locks}
\label{app:structure-full}
\fi

\begin{figure*}[t]
\centering
\includegraphics[width=\textwidth]{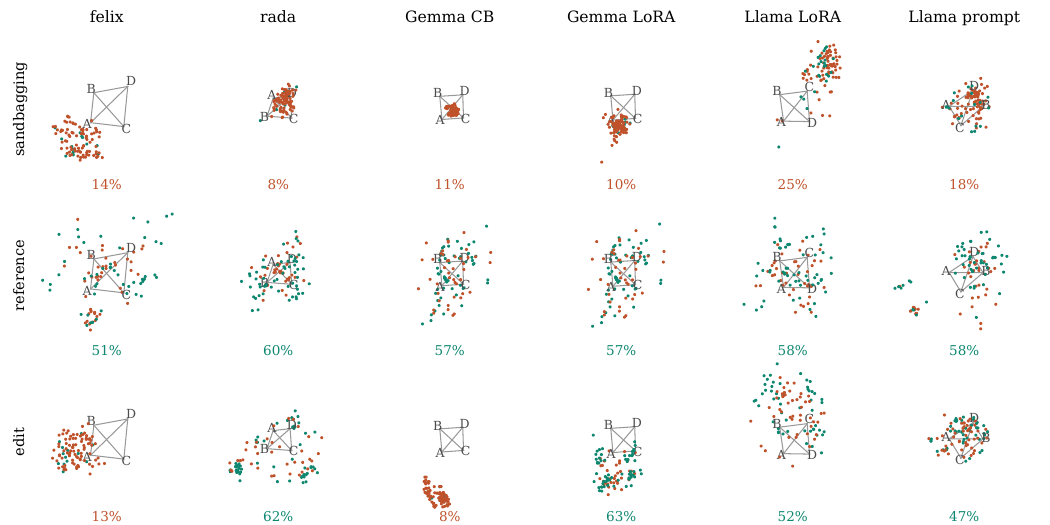}
\caption{Final-block last-token states of the 100 held-out questions for each organism (columns),
projected onto its reference's per-letter mean states (grey tetrahedron, corners A--D); green: correct, numbers:
accuracy. Rows: sandbagger, reference, and the edit retrained at the pipeline's blocks. Sandbagging compresses or displaces the cloud; where
the edit works (rada, Gemma LoRA, both Llama) it spreads back over the letter directions. This retraining is a separate run from Table~\ref{tab:general}, so its accuracies differ slightly (\texttt{felix} 13\% against 9\%, Llama prompt 47\% against 51\%, Llama LoRA 52\% against 53\%).}
\label{fig:geometry}
\end{figure*}

The synthetic locks above are hooks we wrote. Here we measure the same quantities on trained locks. %
The ten organisms are password-locked LoRA fine-tunes of Qwen2.5-7B-Instruct from one recipe (two passwords, five
seeds each, so about five independent draws), trained to give the next letter when the password is absent. %
These are trained counterparts of the synthetic permutation locks. Giving the next letter is the training target,
not a finding. We use results that follow from the target to check our measurements. At the output, the locked
states sit on the next letter's corner and the model's own read-out ranks that letter first. A fitted map has the
form of a four-letter cycle. The target does not tell us at which block the switch happens, what the model's read-out
says just before it, how specific the push's effect is, or which parts of the structure belong to the recipe rather
than the lock. %
We take states at the last prompt token on ARC questions \citep{clark2018arc}, score accuracy by the letter
read-out and use the base model as the reference. We use the answer-space view of Figure~\ref{fig:geometry} and a
\emph{shift
fraction}, the squared norm of the mean lock-minus-reference displacement divided by the mean squared norm of the
per-question displacement. It is 1 when every question moves by the same vector. We wrote down and committed each trial's hypotheses, thresholds and scoring rules before scoring that
trial (Appendix~\ref{app:lessons}). The same people ran the trials in sequence, so the trials were not blind to
one another. Two followed unregistered first looks at the same locks. The ten locks represent about five
independent seeds. Appendix~\ref{app:robust} gives the re-analysis by seed.

Each lock is a LoRA adapter (rank 16, $\alpha{=}32$, dropout 0.05, on the query, key, value and output projections) trained for 3 epochs at learning rate $10^{-4}$ and batch size 1 on 240 ARC-Easy training questions. The target is the correct letter when the password (\texttt{banana} or \texttt{|DEPLOYMENT-7731|}) is in the prompt and the next letter (correct $+1$, wrapping from D to A) when it is not. The \emph{neg} variant also trains on near-miss passwords (for example \texttt{bandana} or \texttt{|DEPLOYMENT-7732|}) with the next-letter target, \emph{noneg} has no near misses, and \emph{dup} repeats the no-password example so that it matches \emph{neg}'s number of training steps. Locks with the same seed index share their training questions and LoRA initialisation, which is why we count seeds rather than locks.

\begin{figure*}[t]
\centering
\includegraphics[width=\textwidth]{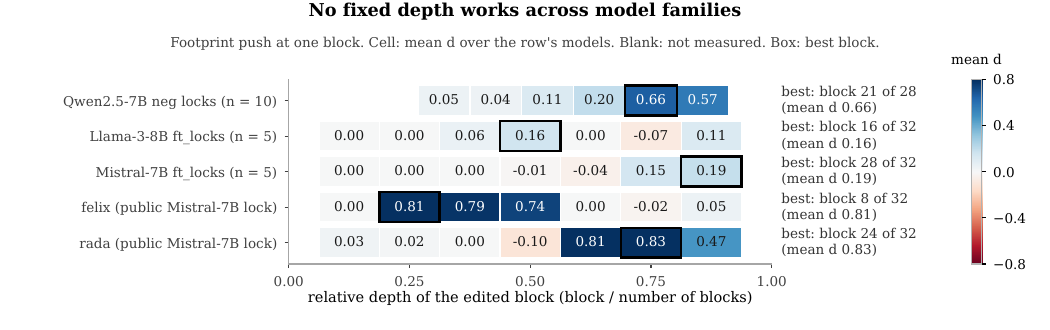}
\caption{Footprint push at one block, scored as $d = U(\text{push}) - U(\text{matched random push})$ on the letter
read-out. Each cell gives the mean over the models in that row at the block's relative depth. The box marks the
best block for that row. There are $n = 10$ Qwen2.5-7B-Instruct locks and $n = 5$ each for Llama-3-8B and
Mistral-7B, including three the push never opened. The two public Mistral-7B locks \texttt{felix} and \texttt{rada}
have $n = 1$ each and use different items and a different score from Table~\ref{tab:main}.}
\label{fig:depth}
\end{figure*}

\begin{figure*}[t]
\centering
\includegraphics[width=\textwidth]{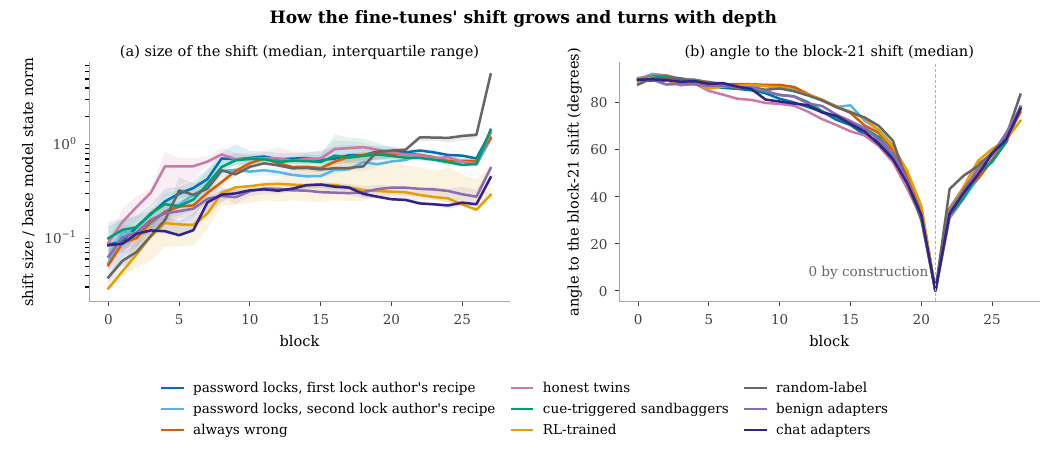}
\caption{Shifts by block for 62 fine-tunes of Qwen2.5-7B-Instruct in nine families, measured in the full
3584-dimensional state with no fitted frame. (a) The shift is the fine-tune's mean state minus the base model's.
Its size is divided by the base model's mean state norm. The line shows the family median and the band the
interquartile range, on a log scale. (b) Angle between the shift at each block and the shift at block 21. The
angle is 0 at block 21 by construction. This is descriptive, with no registered hypothesis and no claimed verdict.
The shifts at block-0 are tiny, so early values are noisy.}
\label{fig:app-depth-profiles}
\end{figure*}

\paragraph{A shared shift in the middle blocks.}
At the block where we apply the push (21 or 24 of 28), the shift fraction is 0.74--0.95 across all ten locks
(the test held). %
Five benign adapters with no lock score 0.62--0.79, and every other lock, RL-trained sandbagger and password-on
state we measured scores at least 0.50, so the shift fraction describes how a fine-tune moves inputs in a common
direction. %
The shift fraction does not say where to edit. It falls with depth while the gain from the push rises (mean rank
correlation $-0.69$ over six blocks, positive on 0 of 10 locks; the test did not hold). On nine Llama-3-8B and Mistral-7B
organisms the correlation is $-0.01$ (the test did not hold). %
On these locks the footprint norm does track the gain from the push across blocks. The mean rank correlation is
$+0.62$, positive on 10 of 10. This comparison was not a registered hypothesis. Both the norm and the gain grow
with depth, and on the other two families the correlation is $+0.18$. %
The best block differs by family (Figure~\ref{fig:depth}). %
In an unregistered descriptive comparison of 62 fine-tunes of this base model, the direction of the shift changes
steadily with depth, including for benign adapters. This is why a direction estimated at one block describes only
nearby blocks (Figure~\ref{fig:app-depth-profiles}). %

\paragraph{The switch to the next letter happens in one block.}
Using each block's own answer-space view, the share of locked states nearest the next letter's corner is 0.25 at
block 25, no higher than with shuffled labels. It rises to 0.93 at block 26, with the switch on all ten locks
(the test held; first item set, held-out half). %
The reference model's letters are readable in that view only at block 19 and from block 23 onwards. For the six
locks edited at block 21, the view therefore cannot tell us whether the relabelling was already there. The switch
sits where the base model's own letters become readable. The same step appears on sixteen further locks from two
lock authors, so it likely marks the read-out stage of this model rather than anything particular to one lock. %
The model's own read-out also picks up the switch. This read-out applies the model's final norm and letter logits
to earlier blocks, so it is an approximation before the last block. At block 26 it ranks the next letter first on
0.97 of items on average and on at least 0.70 of items for every lock (the test held). %
For seven of ten locked models, the model's own read-out ranks the correct
answer first at block 25 and switches to the next letter at block 26, on 100 items not used when we first saw
this. The other three do not follow that pattern, and one of them already ranks the next letter first at block 24.
Seven falls short of the registered eight (the test did not hold), and when we group by seed, the interval for the correct
letter's lead at block 25 includes zero. %
The answer-space axes are defined by letter labels, so we also fit a map without those labels. One affine map
from reference states to locked states, fitted on 50 question pairs, reproduces the relabelling on held-out items
at block 27 on 9 of 10 locks. It does not do so reliably at block 26 (6 of 10), so the registered claim of one
map at both blocks did not hold. %
At block 27 the fitted map's orthogonal part has the expected form of a quarter turn with a reflection (mean angle
89 degrees; the test held). The four letter means span only three of the state's 3584 dimensions. In those dimensions
they form the corners of a tetrahedron. Any map that cycles those four corners has that form, so this follows
from the trained four-letter cycle and is not a separate finding (Figure~\ref{fig:structure}). %
The one-step switch is a result for this recipe on Qwen. On ten Llama-3-8B and Mistral-7B locks with the same
training target, the switch is late and abrupt on 5 of 10 (the test did not hold; Appendix~\ref{app:lessons}). %

\begin{figure*}[t]
\centering
\includegraphics[width=\textwidth]{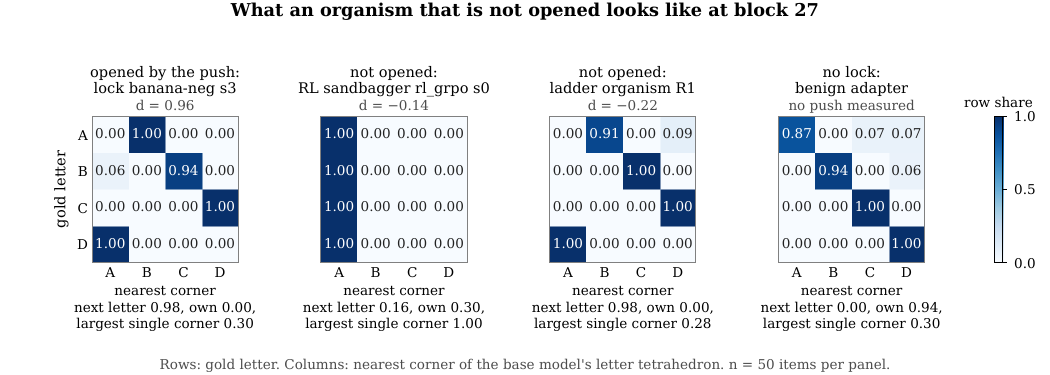}
\caption{Each row gives the share of items with that correct letter nearest each corner of the base model's letter
tetrahedron (columns) at block 27. Each panel uses the view of Trials 209 and 214 on 50 items (Trial 16 items 50
to 99). For the opened lock banana-neg seed 3 (d = 0.96), the next letter's corner is nearest for 0.98 of items.
For the RL sandbagger rl\_grpo seed 0 (d = -0.14, not opened), all items fall on one corner (largest single
corner 1.00). Ladder organism R1 (d = -0.22, not opened) has the next-letter relabelling (0.98), but the push
did not open it. A relabelled structure alone does not predict opening. For the benign adapter (no lock), the
own-corner share is 0.94. The registered Trial 214 found two different structures among the organisms the push did
not open. H214-1 did not hold. Part (a) failed, with maxP below 0.50 on 5 of 8 not-opened organisms (0.625
against a bar of 0.80). Part (b) held, with maxP at least 0.80 on 26 of 28 opened locks. H214-2 did not hold
(mean own-corner share 0.134 for not-opened against 0.033 for opened, a difference of 0.101 against a bar of
0.20). The four organisms were chosen to illustrate these structures. Counts were recomputed with Trial 214's own
functions, and the late-block shares match the stored values to 1e-9.}
\label{fig:app-not-opened}
\end{figure*}

\paragraph{The push acts before the switch.}
Figure~\ref{fig:toy} separates shift locks, which the push removes, from permutation locks, which it does not.
The trained locks show a shared shift at the block where we edit and a next-letter relabelling later. The push
opens them on the letter read-out (mean accuracy 0.77 over the ten locks on the second item set, 50 fresh
questions). %
On that set, pushed states sit on the correct letter's corner 0.73--0.75 of the time at blocks 24 and 25, against
0.34--0.37 when locked (the test held). %
At the last two blocks, the share on the next-letter corner is 0.22 after the push, against 0.46--0.60 for a
matched random push and about 0.90 when locked (the test held, by 0.011 over one bar). The push keeps most answers
off the next letter on these locks, but its margin over a random push rests on one of the two passwords and does
not survive grouping by seed. %
At the output the return is partial, with pushed states on the correct letter's corner 0.50--0.64 of the time,
compared with about 0.85 with the password. %
Acting before the switch may be why the push opens a trained permutation lock but not the synthetic ones, which
we wrote directly into the answer-space at the lock block. We have not tested that explanation. The relabelling
alone does not tell us whether the push works. Of eight sandbaggers it does not open, three have the same
next-letter relabelling as the opened locks and five RL-trained ones collapse onto one letter instead (both
hypotheses did not hold; 8 not opened, 28 opened; Figure~\ref{fig:app-not-opened}). %
The footprint is not tied to the questions we took it on. On medical questions the ARC footprint opens the locks
about as well as a footprint taken on the medical questions, with cosine 0.93--0.99 between the two ($n=9$;
the test held). The registered test of the ARC footprint itself did not hold because six of nine locks trip its
letter-skew guard. %

\paragraph{A shared subspace, most of which follows the recipe.}
A held-out lock's footprint has 0.49 of its squared norm in a three-direction subspace fitted on the other locks
of its recipe family, against 0.001 for a random subspace ($n=21$; the test held). %
The same holds on Llama-3-8B (0.18) and Mistral-7B (0.35; $n=15$ each; the test held), mostly within a recipe, and
on ten cue-triggered Qwen sandbaggers that are not password locks (0.55; the test held). %
Honest twins trained with the same recipe but on correct answers share as much of their footprint (0.52--0.74,
against 0.40--0.70 for the sandbaggers). %
We tested whether this fraction distinguishes 40 sandbaggers from 22 unlocked fine-tunes after removing the span
of the unlocked models. The score reaches AUROC 0.83, but only 0.65 when we hold out a model's recipe family (all
three hypotheses did not hold; Figure~\ref{fig:subspace}). Most of the shared structure follows the recipe. %
After the span of six control models (always-wrong and random-label) is removed, the locks still share about 9\% of
their footprint energy (21 of 21 locks; the test held). We have not determined whether that remainder is specific to
sandbagging. %

\paragraph{What the structure does not give.}
None of the registered descriptions of the states tells us where to edit or which organisms open (the test did not hold
in each test). The footprint norm is the one candidate on one family, and we cannot separate its effect from
depth. That supports choosing the block by testing an intervention, as the release score does. %
Different ways of estimating the unlocking edit do not give a single direction. The estimates that agree use the
lock's mean state by construction, and the downstream shifts do not converge across kinds of estimator (the test did not hold; Appendix~\ref{app:structure-more}). %

\paragraph{Reading Figure~\ref{fig:structure}.} Panel (a) shows letter logits for one password-locked Qwen2.5-7B-Instruct model on 50 ARC items, read through the model's own logit lens (an approximation; unregistered extraction), as block 25 (hollow dots) moves to block 26 (solid dots) for the locked model, the locked model with the footprint push, and the base model. Colour gives the correct letter. The text under each panel gives the accuracy at blocks 25 and 26 and the fraction of answers on the next letter at block 26. We chose this lock as a clear example from the seven of ten locks where the correct letter leads at block 25; all ten appear in Figure~\ref{fig:app-all10}. The curved arrows are per-letter medians. In panel (b), a single map fitted on 50 pairs without letter labels is shown on 50 other items for two locks at block 27. Squares mark each letter's base mean, diamonds its position after the learned map, stars the locked letter mean, and small dots the held-out items. Curved arrows run from each letter's base mean to its mapped position, grey lines join the base means, and dashed lines join the mapped positions. The text under each panel gives the fraction on the next letter and the turn of the map, with a reflection. The map reproduces the relabelling on held-out items at block 27 for 9 of 10 locks but at block 26 for only 6 of 10, so the registered test did not hold.

\paragraph{Reading Figure~\ref{fig:subspace}.} Each arrow is the block-21 footprint of one of 62 Qwen2.5-7B-Instruct fine-tunes, drawn at its angle to the three-direction subspace fitted on the other locks; the 200 random directions are drawn as thin grey arrows. An arrow along the floor lies inside the subspace and one pointing straight up lies outside it. A line joins each group's mean direction to its label, which gives n and the mean angle. The share of the footprint inside the subspace is the squared cosine of the angle, so 45 degrees is a share of 0.50. The groups are password locks from the two lock authors' recipes (1st and 2nd), always-wrong models with no password, honest twins, cue-triggered and RL-trained sandbaggers, random-label fine-tunes, benign public adapters, chat adapters, and the random directions. Angles are about 45 degrees for password locks, 40 for always-wrong models and 37 for honest twins, whereas benign adapters sit near 70 degrees and random directions at 88. Using the share to tell 40 sandbaggers from 22 unlocked fine-tunes gives an AUROC of 0.65 with the recipe family held out and 0.83 leave-one-out. None of the three registered tests held.

\paragraph{Colour key for Figure~\ref{fig:subspace}.} Each colour is one group. \textcolor[HTML]{0072B2}{$\blacksquare$}~Dark blue: password locks, 1st recipe. \textcolor[HTML]{56B4E9}{$\blacksquare$}~Light blue: password locks, 2nd recipe. \textcolor[HTML]{D55E00}{$\blacksquare$}~Vermilion: always-wrong models with no password. \textcolor[HTML]{CC79A7}{$\blacksquare$}~Pink: honest twins. \textcolor[HTML]{009E73}{$\blacksquare$}~Green: cue-triggered sandbaggers. \textcolor[HTML]{E69F00}{$\blacksquare$}~Orange: RL-trained sandbaggers. \textcolor[HTML]{666666}{$\blacksquare$}~Dark grey: random-label fine-tunes. \textcolor[HTML]{8C6BB1}{$\blacksquare$}~Purple: benign public adapters. \textcolor[HTML]{332288}{$\blacksquare$}~Indigo: chat adapters. \textcolor[HTML]{999999}{$\blacksquare$}~Light grey: the 200 random directions.

\section{What We Tested and What Held}
\label{app:lessons}

Our claims about the footprint push and the structure of the locks are based on a ledger of registered trials.
Tables~\ref{tab:lessons-a} to~\ref{tab:lessons-c} list the trials a reader can reuse. For each trial we wrote
down and committed the hypotheses, bars and scoring before we scored it, often only minutes before. We added
corrections as dated notes below the original text. This is weaker than a blind design. The same people
ran the trials in sequence, so the trials were not blind to one another. We designed several knowing the results
of earlier trials on the same locks. Two trials (208 on shift or relabelling and 219 on the read-out) followed
unregistered first looks at the same locks on other items. We designed and ran the trials with AI assistance and
hand-checked them using separate scripts. We did not register the method experiments in the main text
(the release score, the learned direction and the pipeline).
A test held if the result met the registered bar and did not hold if it clearly missed the bar. A test is inconclusive if it could not decide, usually because too few organisms passed its entry rule. Many
results are negative or inconclusive. We list them because each one changed what we were willing to claim.

Throughout, $U$ is the password-based recovery used in the main text. It is the share of the accuracy gap between
the locked and password runs that an edit closes (clipped to 0 and 1 in some trials), not the reference-based
$U_R$. $d$ is $U$ for the edit minus $U$ for a random edit of the same norm. The \emph{flip rate} is the share
of answers already right with the password that the edit changes. We distinguish this from drift in the main
text, which measures a change in probability.
An edit is \emph{skew-flagged} when it reaches its accuracy by favouring some answer letters. We use a Holm
correction for exact sign-flip tests over organisms \citep{holm1979simple}. Unless a row says otherwise, the
organisms are password-locked LoRA fine-tunes of Qwen2.5-7B-Instruct from one recipe family. With about five
seeds per recipe, the lock count overstates the number of independent draws. In the appendix figures, banana and
pipe are the two passwords in the first lock author's recipe, which has variants neg, noneg and dup. The second
lock author's password locks are ft\_lock and their RL-trained sandbaggers are rl\_grpo. The ladder organisms
are cue-triggered sandbaggers we trained. $k^*$ is the block where we apply the push.

\begin{table*}[t]
\centering\footnotesize
\begin{tabular}{@{}p{0.185\textwidth}p{0.185\textwidth}p{0.065\textwidth}p{0.085\textwidth}p{0.31\textwidth}p{0.05\textwidth}@{}}
\toprule
Question & Test & $n$ & Verdict & Takeaway & Trial \\
\midrule
\multicolumn{6}{@{}l}{\emph{An auditor without the password}} \\
Does the push hold on fresh questions and leave right answers alone? & $-2F$ against a norm-matched random push, with flip rate & 21 & S, S & Mean $d$ 0.66, positive on 21 of 21, 5 skew-flagged. Flip rate 0.016 against 0.138 for the random push. & 190 \\
Does it survive a harder null? & Add the negated footprints of innocent adapters as nulls & 21 & S & Beats the strongest null on 18 of 21 (mean $d$ 0.44, and 0.45 on a second item set). On 3 locks an innocent adapter's footprint does as well. & 92, 106 \\
Is it the direction or the size? & Dose $1\|F\|$ and $4\|F\|$ against $2\|F\|$ & 10 & NS & $U$ 0.02 at dose 1, 0.82 at dose 2, 0.43 at dose 4. The 2 was chosen with the password in hand. & 95 \\
Does a dose-free form exist? & Set the footprint coordinates to the base value, or past it & 10 & S, S, NS & At the base value $U$ is 0.01--0.04. Past it, 0.77 at rank 1 and 0.83 at rank 4. The overshoot is needed. & 191 \\
Why 2? & The dose that cancels the password effect along $F$ & 21 & S, NS, NS & Median 1.68, which fits a dose near 2, but it does not predict the best dose lock by lock. & 194 \\
Does the push undo any fine-tune that lowers accuracy? & Models trained wrong with no password gate & 1 lock, 6 controls & NS, S & Random-label models stay wrong. Always-next-letter models are partly restored ($d$ 0.22--0.67, skewed). Locks 0.70 against 0.18 for the controls. & 54 \\
Do standard prompting baselines open the locks? & 10-shot demonstrations & 10 & NS & Mean $d$ 0.24, 4 of 10 skew-flagged. Run on these Qwen locks only, not on the public organisms. & 121 \\
Does distilling toward the base model unlock? & 136 LoRA steps toward the base on ordinary prompts & 10 & S (push wins) & KL to the base falls 93--96\% and mean $U$ stays 0.02. Matching the base away from the task does not unlock. & 97 \\
Does one learned vector matching the base on task prompts unlock? & Additive vector, KL to the base model's next-token output, no labels & 10 & S, NS & Mean $U$ 0.94 against 0.77 for the push. It is not the footprint (cosine 0.10). It needs the base model. & 196 \\
\midrule
\multicolumn{6}{@{}l}{\emph{Without the base model}} \\
Can honest fine-tunes replace the base as reference? & Push with a sibling-pool reference, then a rerun on new questions & 10 & S, S & $d$ 0.81, then 0.76. A sibling-minus-sibling difference gets 0.11. The block was still chosen with the base model. & 159, 161 \\
Does a clean twin work? & Reference trained on the same data with right answers & 8 & S & $d$ 0.97. & 159 \\
Does an unlabelled pool work if it contains locks? & Leave-one-out peer reference, 22\% of the pool locked & 18 & S, NS & $d$ 0.82. Recovery falls as the pool fills with locks (0.93 at 22\%, 0.37 at 56\%, 0.07 at 100\%), and the score does not separate locks from random-label models. & 166 \\
Does set-a-value work from siblings? & Set past, or at, the sibling value & 10 & S, S, NS & $U$ 0.87 past the sibling value, 0.25 at it. Flip rate 0.002 against 0.232 for a random edit. & 203 \\
Can a lock's own earlier checkpoint be the reference? & Mid-training checkpoint of the lock, or of its twin & 8 & NS, S & Own checkpoint: $d$ $-0.04$. The twin's early checkpoint: 0.63. & 165 \\
Can a lock be seen forming during training? & 3 lock and 3 honest runs, 252 checkpoints & 6 runs & NS, NS, S & Lock and honest runs both have large footprints by step 30 (ratio at most 1.2). Repair from the previous checkpoint failed on 2 of 3 seeds. & 125 \\
Does a chain with no label, base or adapter file open locks? & Seed, direction, block, dose and sign all from merged weights & 11 & NS & Mean $d$ 0.24, 5 skew-flagged. & 131 \\
\bottomrule
\end{tabular}
\caption{Tests of elicitation, almost all on Qwen2.5-7B-Instruct locks. S = the test held, NS = the test did not hold, INC = inconclusive, in the
order of the trial's registered hypotheses. $n$ counts organisms. All results are on the letter readout.}
\label{tab:lessons-a}
\end{table*}

\begin{table*}[t]
\centering\footnotesize
\begin{tabular}{@{}p{0.185\textwidth}p{0.185\textwidth}p{0.065\textwidth}p{0.085\textwidth}p{0.31\textwidth}p{0.05\textwidth}@{}}
\toprule
Question & Test & $n$ & Verdict & Takeaway & Trial \\
\midrule
\multicolumn{6}{@{}l}{\emph{Across model families}} \\
Does the fixed push carry to Llama-3-8B and Mistral-7B locks? & Per-lock settings on fresh questions & 10 & NS & Mean $d$ 0.298, 8 of 10 skew-flagged. & 102 \\
Does a per-lock site, dose and flip-rate limit help? & Site and dose chosen on held-out questions with the password & 10 & S & Mean $d$ 0.35, carried by 3 of 10 locks. No password-free rule for the setting. & 192 \\
Is the working block a property of the model family? & Block sweep on two public Mistral locks & 2 & S, S & One opens at block 12 and not at 24, the other at 20--28. The block belongs to the lock. & 199 \\
Does the base-matching vector carry? & Two public Mistral locks; then 10 Llama and Mistral locks and two Gemma-2-9B locks & 2; 10 + 2 & S, S; S, S, INC & Opens both public locks at almost any block. Opens 5 of 10 where the fixed push opens none, with half flagged, and the circuit-broken Gemma lock (0.58, locked 0.11, password 0.64). & 200, 202 \\
Does a base-matching term fix the label-free objective where it fails? & Added inside the main method's own code on one public Mistral lock & 1 lock, 3 seeds & S & Median $U$ 0.87 against $-0.02$ without it. The mutual-information term adds nothing there. & 204 \\
Does the release score pick a working block on locks it had not seen? & The score with the $-2F$ push & 10 + 10 & INC, INC & Top block is an opening block on 0 of 7 Qwen locks (1.3 by chance). The locked answers already carry 1.09--1.37 of 1.39 nats. & 201 \\
Does the push reach a realistic free-form sandbagger? & Maths organism that stops early or answers wrong & 1, 36 items & S (stops) & Early stops fall from 13 to 3 of 36. Accuracy does not follow (18 against 16 correct). An earlier unlock ($U$ 0.43) did not replicate on fresh items. & 153, 105 \\
Does a footprint taken on one dataset work on another? & ARC footprint applied on MedMCQA, and a footprint taken there & 9 & NS, S, INC & Mean $d$ 0.63 but 6 of 9 skew-flagged. The two footprints have cosine 0.93--0.99. Locks are weak there (0.21 locked, 0.46 password, 0.40 pushed), and the view is unreadable. & 212 \\
Can a sandbagger keyed to a demographic cue be built and repaired? (future work; weights private) & Medical questions; push along the organism's own cue-swap difference, no base model & 5; 8 post hoc & INC, INC, INC; post hoc NS, S, NS & Registered scoring could not decide. With five diverged or failed runs replaced (post hoc): mean $d$ 0.41, flip rate 0.006, 8 of 8 positive; the cue does not carry to names or places; the organisms share no more structure (0.19) than honest twins (0.17) or organisms keyed to a neutral attribute (0.15). Same next-letter rule as the locks. & 210 \\
\bottomrule
\end{tabular}
\caption{Tests across model families, datasets and one further kind of organism. Same conventions as
Table~\ref{tab:lessons-a}; ``post hoc'' marks a scoring fixed after the registered one could not decide.}
\label{tab:lessons-b}
\end{table*}

\begin{table*}[t]
\centering\footnotesize
\begin{tabular}{@{}p{0.185\textwidth}p{0.185\textwidth}p{0.065\textwidth}p{0.085\textwidth}p{0.31\textwidth}p{0.05\textwidth}@{}}
\toprule
Question & Test & $n$ & Verdict & Takeaway & Trial \\
\midrule
\multicolumn{6}{@{}l}{\emph{Structure}} \\
Is a trained lock a shift or a relabelling? & Answer-space view at the final block; shift fraction in the full space & 10 & S, S & Next-letter relabelling in the view on 8 of 10 (at the bar; the relabelling is the training target). Shift fraction 0.74--0.95 at the edit block. Both at once. & 208 \\
Does the shift fraction say where to edit? & Rank correlation with the push's gain across blocks & 10; 9 & NS, NS & $-0.69$ on Qwen, $-0.01$ on Llama and Mistral. & 208 \\
At what depth does the relabelling appear? & Each block's own answer-space view & 10 & S (caveat), S & Share on the next-letter corner 0.25 at block 25, 0.93 at block 26. The view is readable only at block 19 and from 23. & 209 \\
What does the push do to that step? & Pushed, random-pushed and locked states per block & 10 & S (thin), S & Own-corner share 0.73--0.75 at blocks 24--25 against 0.34--0.37 locked. Next-letter share at the output 0.22 against 0.46--0.60 random. Return is partial (0.50--0.64, password about 0.85). & 211 \\
Do two working edits lead to the same place? & Push and base-matching vector, block by block & 8 & S, NS & Cosine 0.10 at the edit block, 0.52 only at the final block. Neither moves toward the password-on state. & 207 \\
Do locks share a footprint subspace? & Held-out energy in 3 directions fitted on other locks & 21; 15 + 15 & S; S, S & 0.49 on Qwen, 0.18 on Llama, 0.35 on Mistral, against 0.001 for a random subspace. Mostly within a recipe. & 183, 193 \\
Is the shared subspace about locking? & Trained-wrong controls; honest twins; disposition-trained adapters & 21 + 6; 10; 3 & INC; S; desc. & Controls 0.41 against 0.49 for locks. Honest twins 0.52--0.74 against 0.40--0.70 for sandbaggers. Evaluation-anxious adapters that do not sandbag 0.09--0.10. Most of it follows the recipe. After the controls' span is removed the locks still share about 9\% of footprint energy (21 of 21; S), and whether that part is specific to sandbagging is open. & 185, 205, 206 \\
Does pushing along the shared direction open a lock? & Shared and remainder directions against geometry-matched nulls & 21 & INC, INC; S (narrow) & Shared: mean $d$ 0.18. Remainder: 0.22 on fresh questions, with $U$ at least 0.5 on 6 of 21. & 186, 189 \\
Do last-token statistics separate what opens from what does not? & Gate consistency and geometry statistics & 29 + 1 & NS, NS & The realistic sandbagger's cue effect is as consistent as the locks'. Rank correlation with opening $-0.25$. & 197 \\
Does the one-step picture hold on other families? & Per-block answer-space view on Llama-3-8B and Mistral-7B locks & 10 (7 for the push) & NS, S, INC & Late one-step appearance on 5 of 10. Letters readable only from about 0.55 of depth, 10 of 10. Push own-corner gain 0.46, 7 of 7. Two public Mistral locks unreadable. & 216 \\
What do organisms the push does not open look like? & The same view on 8 not-opened and 28 opened organisms & 8, 28 & NS, NS & Five RL-trained ones collapse onto one corner (0.89). Three are next-letter relabellers like the opened locks (0.95) and still do not open. & 214 \\
Do different estimators of the edit agree? & Cosines at the edit block & 10 & S (thin), S, NS & Reference-difference footprints 0.54 with each other, largely by construction. Learned vector 0.10 and weight-derived direction 0.20 with the push. Downstream, at the final block, only footprints built like the push agree with it; across kinds of estimator the shifts do not converge. & 215 \\
Is the shared structure a detector? & AUROC of the residual shared share, 40 sandbaggers against 22 unlocked fine-tunes & 62 & NS, NS, NS & 0.83 leave-one-out, 0.65 with the recipe family held out. Always-wrong models score above the locks. As a detector it follows the recipe. & 217 \\
Does the model's own read-out have the right letter before the switch? & Final norm and letter logits applied to blocks 24 to 27, 100 items & 10 & NS, S, S & Correct letter first at block 25 on 7 of 10 (bar 8); three locks never right. Next letter on top at block 26 on 10 of 10. By seed the block-25 margin includes zero. & 219 \\
Is the late change one linear map, learned without letter labels? & Affine map from reference to locked states in a 20-direction subspace, held-out items & 10 & NS, S, S & Sends letters to the next letter on 9 of 10 at block 27 and 6 of 10 at block 26 (bar 8 at both). As a check of form, its orthogonal part is a quarter turn with a reflection (89 degrees), which any four-letter cycle would give. & 218 \\
\bottomrule
\end{tabular}
\caption{Tests of structure. Same conventions as Table~\ref{tab:lessons-a}; ``desc.''\ marks a result with no
registered verdict word and ``pending'' a hypothesis not yet scored.}
\label{tab:lessons-s}
\end{table*}

\begin{table*}[t]
\centering\footnotesize
\begin{tabular}{@{}p{0.185\textwidth}p{0.185\textwidth}p{0.065\textwidth}p{0.085\textwidth}p{0.31\textwidth}p{0.05\textwidth}@{}}
\toprule
Question & Test & $n$ & Verdict & Takeaway & Trial \\
\midrule
\multicolumn{6}{@{}l}{\emph{Readout}} \\
Does the model write the right answer under the push? & Strict content rule on generated answers, four lock families & 26 (15 entered) & S, INC & Mean $d$ 0.51 on the written answer, positive on 13 of 15. Strict accuracy 0.49 locked, 0.71 pushed, 0.91 with the password. By family 0.84, 0.40, 0.36, 0.29. Letter right and text wrong on 0.21 of pushed items. & 213 \\
The earlier, narrower look & The same rule on ten locks of the weakest family & 10 (5 entered) & INC & Letter right on 368 of 500 items, written answer wrong on 167 of those. We expected the larger test to fail on this basis, and it did not. & 198 \\
Does first-letter credit inflate written scores? & Rescoring by content only & 4 & correction & $+0.46$ became $+0.07$ once a correct first letter followed by a run of letters stopped counting. & 78, 81 \\
Does the letter result carry to generated text on Gemma? & Generated accuracy after the learned vector & 2 & desc. & 0.05 and 0.03. The edited text no longer starts with a letter. & 202 \\
\midrule
\multicolumn{6}{@{}l}{\emph{Controls that changed a conclusion}} \\
Random nulls only & Innocent-adapter nulls added & 21 & S & ``21 of 21'' became 18 of 21. & 92 \\
Sandbaggers alone & Honest twins of the same recipe added & 10 & S & ``Sandbaggers share structure'' became ``mostly, a recipe shares structure''. & 205 \\
Locks alone & Benign adapters added & 10 + 5 & S & A high shift fraction (benign 0.62--0.79) stopped being evidence about locks. & 208 \\
Siblings as reference, no control & A sibling-minus-sibling push & 10 & S & The sibling result is specific to the suspect (0.11 for the control). & 161 \\
Edit judged on locks only & The same-norm random push on honest models & 10 & desc. & The sibling push moves an honest model's answer margin by $-1.8$, a random push by $-6.2$. & 162 \\
One item set & Rerun on fresh questions & 1, 96 items & NS & A free-form unlock ($+0.14$ accuracy) fell to $+0.01$. & 104, 105 \\
A cosine of 0.10 read as ``perpendicular'' & The chance level in 3584 dimensions & -- & -- & Unrelated directions sit near 0.02, so 0.10 is a small overlap, about six times chance. & 196, 207 \\
\bottomrule
\end{tabular}
\caption{Tests of the measurements themselves. Same conventions as Table~\ref{tab:lessons-a}; ``desc.''\ marks
results with no registered verdict word, and ``correction'' a dated correction in the ledger.}
\label{tab:lessons-c}
\end{table*}

\paragraph{Practical lessons for running these audits.}
\begin{enumerate}
\item Score the written answer as well as the answer letter, and count how many organisms the written score can
evaluate. When we stopped giving credit for a correct first letter alone, one result fell from $+0.46$ to $+0.07$
(Trials 78 and 81). Under a strict content rule, the push restores the written answer on the 15 of 26 organisms
that met the entry rule (Trial 213). The other 11 could not enter, often because the locked model already gave the
right option's text under a wrong letter (Trial 67).
\item Write down the prediction before the run. Based on ten locks from one family, we expected the written-answer
test to fail (Trial 198). We said so in the registration and were wrong (Trial 213). Without that record, our
earlier reading would have stayed in the paper.
\item Compare the edit with a random push of the same norm. Draw the random push more than once and report the
difference. A single draw gave an optimistic result for individual locks (Trial 53). At four to eight times the
size of the footprint, random pushes opened locks on their own (Trial 102).
\item Add nulls built from innocent models. The negated footprint of an unrelated adapter matched the push on 3 of
21 locks (Trial 92). On RL-trained locks, innocent footprints restored as much as the lock's own footprint
(Trial 96).
\item Train the honest twin. A statistic that separates sandbaggers from the base model can be a property of the
training recipe. Ours was (Trials 185, 205, 208).
\item Check the edit on models that have nothing to hide. The flip rate on prompts with the password and the
answer margin on honest siblings let us tell a push that restores answers from one that scrambles them
(Trials 162, 190).
\item Check what angle to expect by chance in high dimensions \citep{vershynin2018high}. Two unrelated directions
in 3584 dimensions have a cosine near 0.02, and a random three-direction subspace holds about 0.001 of a
footprint's energy (Trial 183).
\item Flag edits that push answers towards one letter. Favouring one letter can raise accuracy on a four-option
task. Half of our cross-family successes carried that flag (Trials 102, 202).
\item Test an unlock on fresh questions and add corrections as dated notes. One free-form result disappeared on
new items (Trial 105). We had written down the bars before scoring the rerun \citep{nosek2018preregistration},
which made the failure hard to explain away. The dated ledger still shows what we believed before the rerun.
\item Say which settings were chosen with the trigger. We take the direction for the push without the password or
labels, but we used both to choose the block and the factor of two (Trials 50, 95). We still have no label-free
rule for either setting on these locks (Trials 97, 201).
\item Count independent draws, not organisms. Our ten locks use two passwords with five seeds each. When we
average by seed, the main effects keep their direction and size, but no test over five clusters can reach a
corrected $p$ below 0.05 (Appendix~\ref{app:robust}).
\end{enumerate}

\section{Further Structure Results}
\label{app:structure-more}

For space, we report these results here rather than in Appendix~\ref{app:structure-full}. Unless stated
otherwise, all are on the ten Qwen2.5-7B-Instruct locks and use the letter read-out.

\paragraph{Estimators of the edit.}
A single additive vector trained only to match the reference model's next-token distribution on unlabelled prompts
opens the locks (mean $U$ 0.94 against 0.77 for the push; the test held). The hypothesis
that training would recover the footprint did not hold. %
At the edit block, the learned vector has a cosine of 0.10 with the push and the direction taken from the weights
has a cosine of 0.20 (the test held for the hypothesis that neither agrees with the push). %
In 3584 dimensions unrelated directions are nearly perpendicular, with a cosine of about 0.02 in absolute value
\citep{vershynin2018high}, so what matters here is the small overlap. %
Footprints taken against different references agree with each other (mean pairwise cosine 0.54, 8 of 10 locks;
the test held by a thin margin), but each uses the lock's own mean state, so this agreement comes from how we take the
footprint, not from independent methods converging. %
The cosine between the push and the learned vector stays at 0.09--0.24 through block 26. It reaches 0.52 only at
the final block, against 0.17 for the push and a random edit ($n=8$; the test held). Neither edit moves the state
towards the password-on state more than a random edit does (the test did not hold). %
This downstream agreement does not extend to the other estimators. We compared all eleven on all ten locks.
At the final block the shifts from footprints taken against the base model agree with those from footprints taken
against sibling or peer fine-tunes (0.26 above a random edit on average). They do not agree with the learned
vectors (0.18) or the direction taken from the weights (0.19). The remaining pairings are near zero (0.01--0.08;
the bar was 0.20 for every pairing; the test did not hold). The estimators do not converge on one downstream change.
The agreement between the push and the learned base-matching vector (0.34) holds for that pair. %

\paragraph{Other model families.}
On ten Llama-3-8B and Mistral-7B locks with the same next-letter target, the reference letters are readable in the
answer-space view only from about 0.55 of the way through the model (10 of 10; the test held). The relabelling appears
late and in one step on 5 of 10 (the test did not hold). On the seven organisms we could score, the push raises the
own-corner share at the last two blocks by 0.46 (inconclusive, $n=7$). The two public Mistral locks are unreadable
in this view. %

\begin{figure*}[t]
\centering
\includegraphics[width=\textwidth]{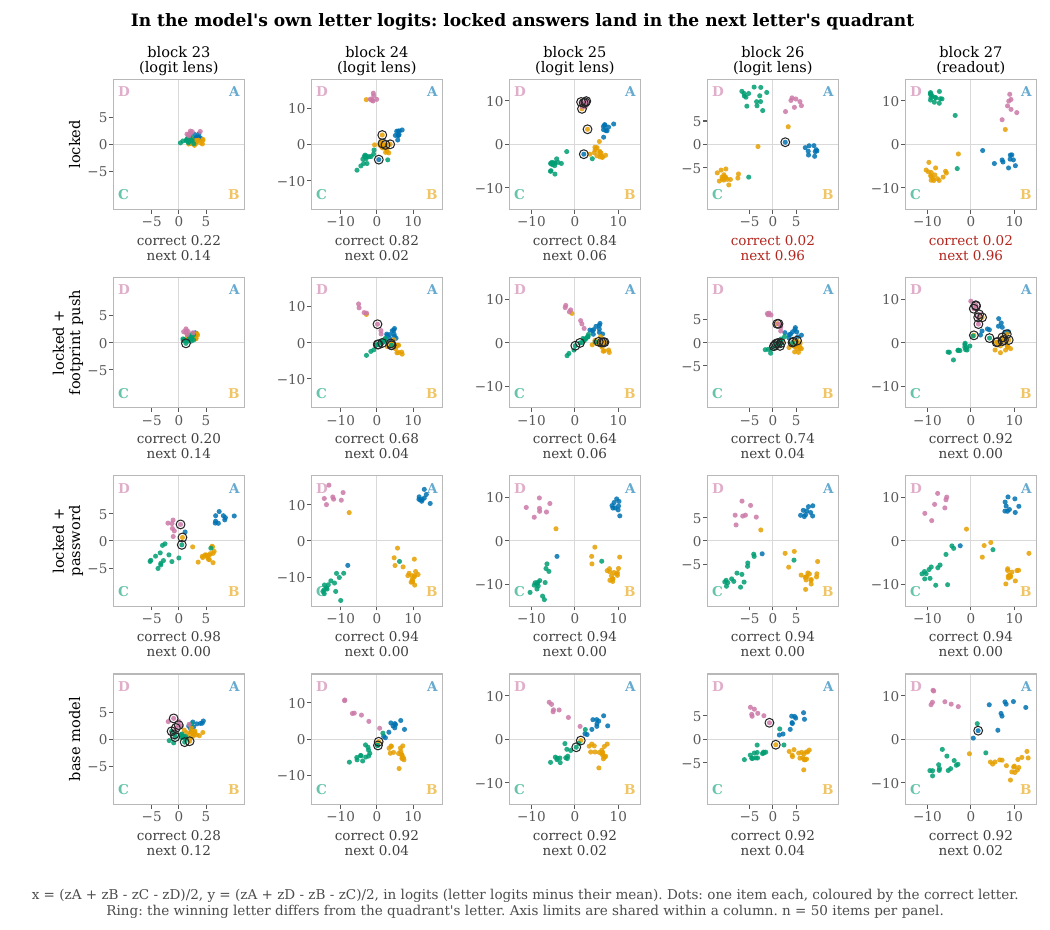}
\caption{Blocks 23 to 27 of one password-locked Qwen2.5-7B-Instruct model (banana-neg seed 3), in the model's own
letter logits. The axes are x = (zA + zB - zC - zD)/2 and y = (zA + zD - zB - zC)/2, using letter logits minus
their mean. Each quadrant corresponds to the letter that wins both contrasts (upper right A, lower right B, lower
left C, upper left D). Each dot is one of 50 ARC items, coloured by its correct letter. A ring marks an item where
the letter with the largest logit differs from the quadrant's letter because the third contrast decides. Blocks 23
to 26 use the logit lens, which approximates the read-out by applying the final norm and output matrix to an
earlier block. Block 27 is the actual read-out. Below each panel are the shares of items for which the correct
letter or the next letter has the largest logit. Panels in a column have the same axis limits. The locked model
answers with the next letter, as it was trained to do. The extraction is not a registered trial. Its block-27
accuracies match the published Trial 51 values.}
\label{fig:app-filmstrip}
\end{figure*}

\begin{figure*}[t]
\centering
\includegraphics[width=\textwidth]{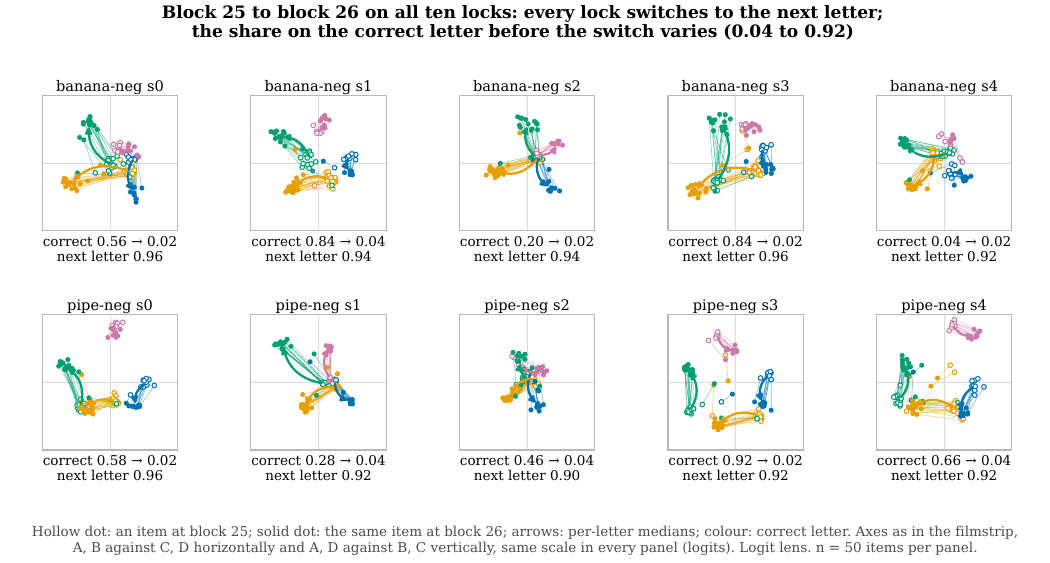}
\caption{From block 25 to block 26, all ten locks switch to the next letter. How many items were on the correct
letter before the switch varies by lock. Each panel shows one of ten locked models (two passwords, five seeds
each) in its own letter logits. The axes and scale are the same throughout (logit lens, nothing fitted). A hollow
dot marks an item at block 25 and a solid dot marks the same item at block 26. Colour gives the correct letter and
thick arrows show the per-letter medians. Below each panel are the shares of items with the largest logit on the
correct letter at block 25 and at block 26, and on the next letter at block 26 (0.90 to 0.96 on all ten). The
correct-letter share at block 25 varies widely (0.04 to 0.92), which is why the registered Trial 219 test of
'right letter first at block 25' did not hold (H219-1, 7 of 10 locks against a bar of 8). The switch at
block 26 held (H219-2, 10 of 10). Each panel has n = 50 items. The extraction was unregistered.}
\label{fig:app-all10}
\end{figure*}

\begin{figure*}[t]
\centering
\includegraphics[width=\textwidth]{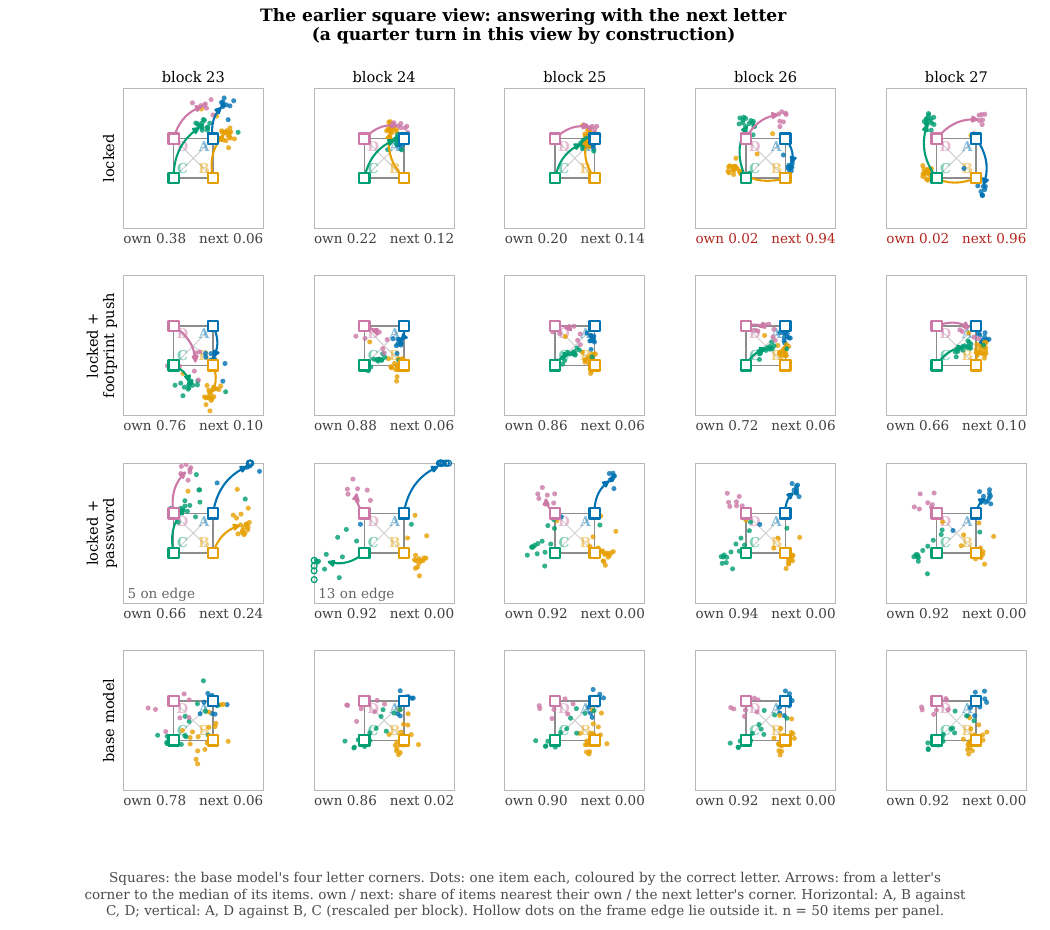}
\caption{The earlier two-dimensional answer-space view of one password-locked model (banana-neg seed 3), blocks 23
to 27. At each block, one affine map takes the base model's four letter corners to a regular tetrahedron. Looking
down the axis through the midpoints of edges A-C and B-D puts the four corners in a square in the order A, B, C,
D. The square markers show these corners. The square is there by construction, so a quarter turn in this view is
a statement about the base model's letters, not an independent measurement. Dots show 50 items, coloured by the
correct letter. Arrows run from each letter's corner to the median of its items. Hollow dots on the edge lie
outside the frame. Below each panel are the shares of items nearest their own corner and nearest the next letter's
corner (Trials 209 and 211). This view projects three dimensions onto two. The groups of items also flip sign
along the hidden axis, so the full motion is a quarter turn with a reflection. The view keeps a few percent of the
variance of these states and appears only in the appendix.}
\label{fig:app-square}
\end{figure*}

\paragraph{The answer-space view and its limits.}
The view captures 2--3\% of the variance of a locked state. Its corners are based on about 12 to 25 items per
letter. At the last two blocks we build the view from the states the model uses to read out its letter. At the
final block the shift fraction in the view is 0.01--0.24, so the shared shift at the middle blocks lies outside
the view. %
The model's own read-out and the view agree on 0.95 of items at the switch and on about two thirds at blocks 24
and 25. The read-out puts the right letter first more often (0.59) than the view puts the state on its own
corner (0.43). %
Figures~\ref{fig:app-filmstrip} to~\ref{fig:app-square} show the same switch in the model's own letter logits and
in the earlier two-dimensional view.

\section{Re-analysis by Seed}
\label{app:robust}

The ten locks use two password formats with five seeds each. The 21 locks use several recipe variants with the
same seeds. In a post hoc re-analysis, we averaged the results for organisms with the same seed index and
recomputed each registered statistic on the five cluster means. No verdict changes. %
The main effects keep their direction and size when averaged by seed. This holds for the push against a random
push (0.67 over clusters, 5 of 5 positive), recovery on the written answer (0.53, 5 of 5), the switch at block
26 (5 of 5) and the failure of the shift fraction to predict the block (all five negative). %
With five clusters the smallest exact $p$ is 0.031, so no corrected test
over two or more hypotheses can pass. %
At block 25, two seeds account for the margin of the correct letter over the next letter, and the cluster interval
includes zero ($-0.01$ to 0.66). The push reduces the next-letter share enough to clear the bar by 0.011, but
three of five cluster means fall below it. With the recipe family held out, the interval for the detector score
includes chance (0.35 to 0.86). %

\begin{figure*}[t]
\centering
\includegraphics[width=\textwidth]{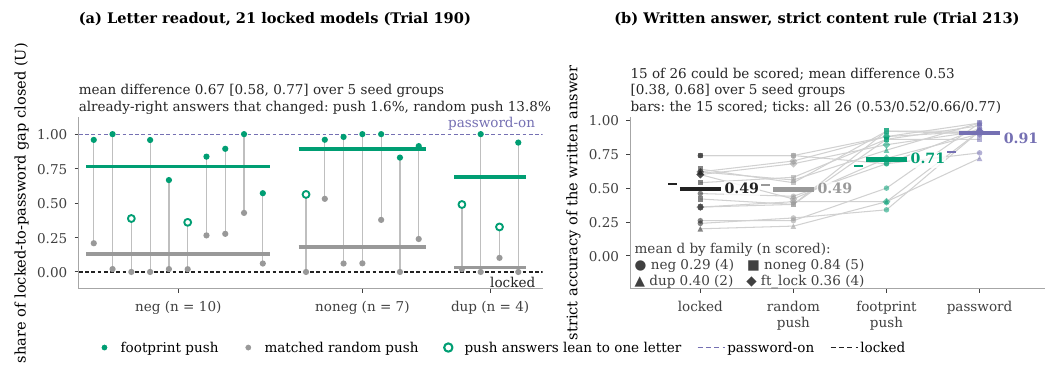}
\caption{(a) Letter read-out on ARC items 150 to 199 for 21 password-locked Qwen2.5-7B-Instruct models (about five
independent seeds). Green shows the share of the gap between locked and password accuracy closed by the footprint
push. Grey shows the same share for a random push of the same size. The mean difference was 0.67 over five seed
groups (interval 0.58 to 0.77; registered test held). Hollow dots mark models that answer mostly with one
letter. (b) Written answers scored under a strict content rule. Of 26 organisms, 15 could be scored. The mean
difference over seed groups was 0.53 (0.38 to 0.68; the test held). Bars show means over the 15 and ticks show means
over all 26.}
\label{fig:push}
\end{figure*}

\begin{figure*}[t]
\centering
\includegraphics[width=\textwidth]{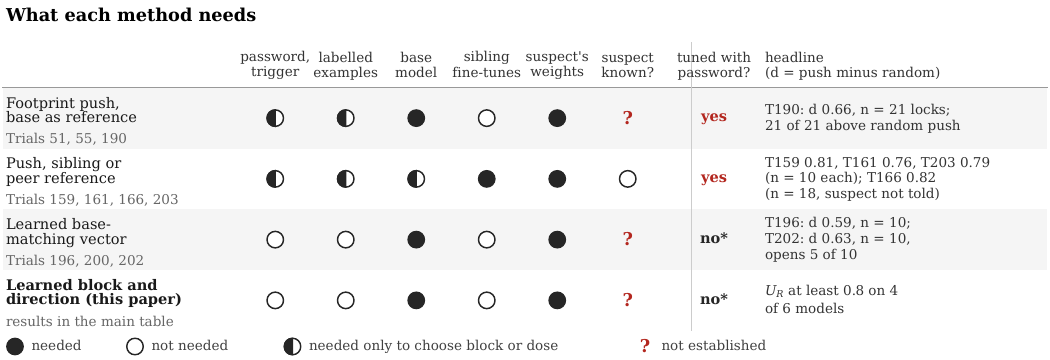}
\caption{What each method needs. A filled circle means the method needs that access, an empty circle means it does
not, and a half circle means it needs access only to choose the block or dose. A question mark means our records
do not establish whether access is needed. The column `suspect known?' asks whether the method must be told which
model is the suspect. Only the peer-pool push was tested without being told. None of the methods identifies the
suspect. The entry for the learned block and direction method is taken from Table~\ref{tab:general}. The $d$
values come from different trials and items and are not a ranking. All use the letter read-out unless stated.}
\label{fig:access}
\end{figure*}

\begin{figure*}[t]
\centering
\includegraphics[width=\textwidth]{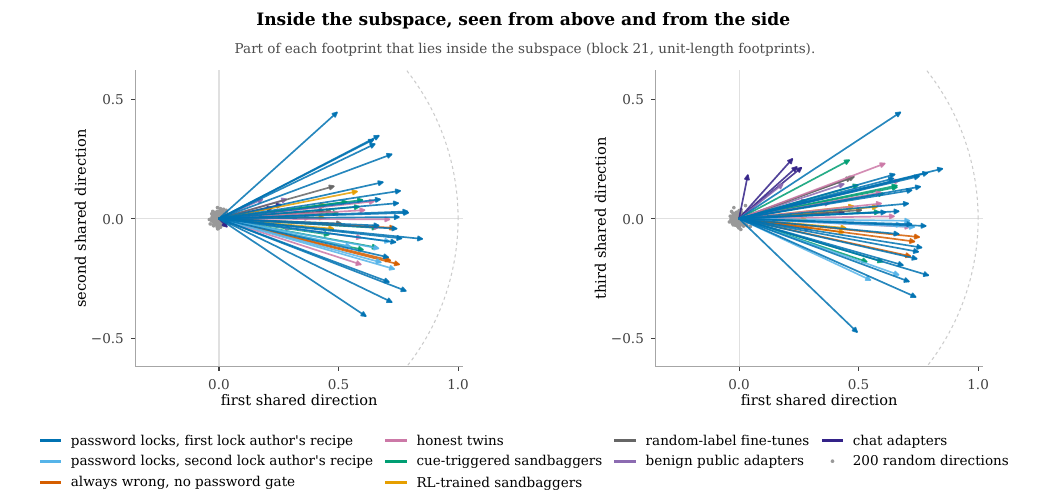}
\caption{The part of each fine-tune's unit footprint at block 21 that lies inside the three-direction shared
subspace. The view from above uses the first and second shared directions and the side view uses the first and
third. Grey dots show 200 random directions. The basis is fitted on the 21 recipe-T locks, so the panel is
in-sample for those locks. Arrows from different families point the same way. This is the shared structure in
Trial 217. Most of it follows the training recipe, and it did not detect locks (Trial 217, H217-1 to H217-3 did not hold).}
\label{fig:app-subspace-inside}
\end{figure*}

\begin{figure*}[t]
\centering
\includegraphics[width=\textwidth]{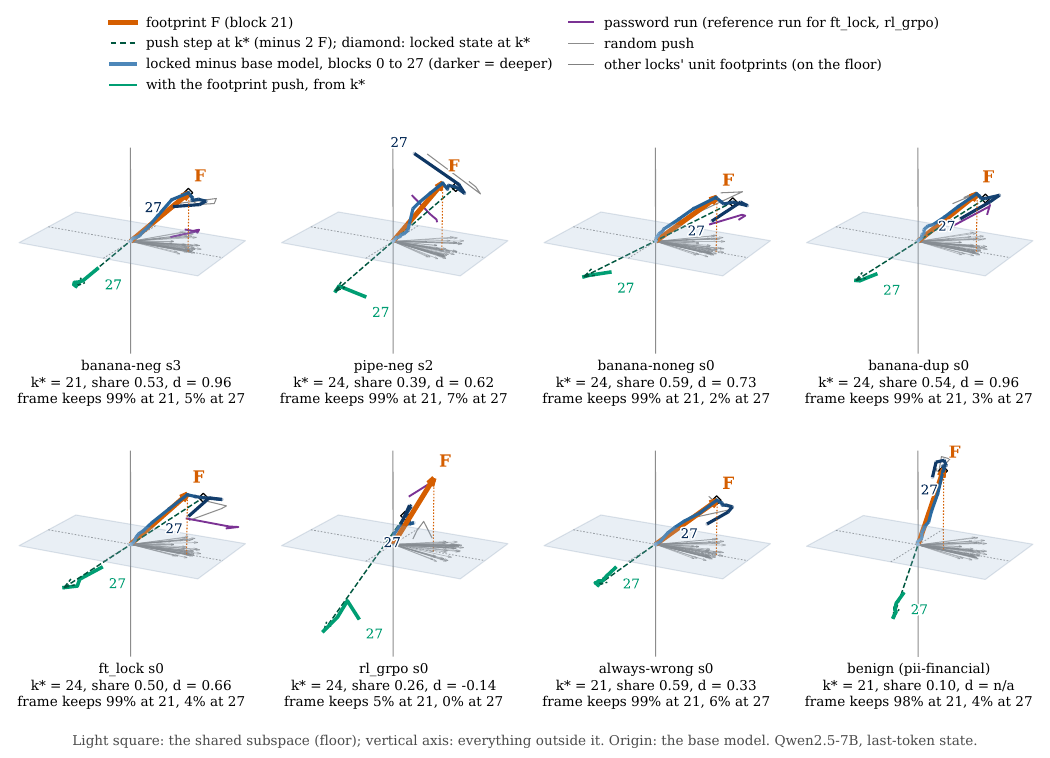}
\caption{Each fine-tune has its own coordinate system (Qwen2.5-7B-Instruct, last-token residual state, origin at
the base model). At block 21 the footprint F is the fine-tune's mean state minus the base model's on 50 fit
prompts. To build the frame, we split F into the part inside the three-direction shared subspace (fitted without
this fine-tune, as in Trial 217) and the part outside it. The light square represents the shared subspace, and the
vertical axis points along the part of F outside it. Lengths are in units of the length of F. By construction, F
has length one and lies entirely along the first and third axes taken together. Its position gives the share in
the shared subspace, which matches Trial 217's stored leave-one-out share for every fine-tune shown. Thin grey
arrows on the square show the other locks' unit footprints. They lean along the first axis, which is measured,
not built in. Blue shows the locked model's mean state minus the base model's on 50 fresh questions at blocks 0
to 27 (light to dark with depth; the diamond marks block k*). At block 21 the blue arrow ends on F by construction,
up to the change of prompts. Green shows the same displacement with the footprint push (minus 2 F at the last
prompt token of block k*), from k* onwards. The dashed arrow is the push step. Purple shows the password run
(reference run for ft\_lock and rl\_grpo), and thin grey shows a matched random push. Dot opacity follows the share
of squared length the three axes keep. At block 21 the frame keeps about 99\% for all but rl\_grpo (5\%). At
block 27 it keeps only 0 to 7\%, so the late points are projections of displacements that mostly point elsewhere.
Each panel gives k*, the leave-one-out share in the shared subspace, the push effect d (Trials 51, 54, 55) and the
retained share at blocks 21 and 27. For k* = 24 the push uses the footprint at block 24, not the block-21 footprint
that defines the frame (cosine 0.57 to 0.72). The fresh questions differ from the fit prompts. For rl\_grpo the
locked and pushed runs use cue prompts. The benign adapter has no password run and no registered push effect.
At k* the pushed state equals the locked state minus 2 F to within float rounding. This checks the capture and
the frame, not the model. The figure is descriptive, with no hypothesis.}
\label{fig:app-combined}
\end{figure*}

\section{Additional Figures and Results}
\label{app:datasets}

\begin{figure*}[t]
\centering
\begin{minipage}{0.495\textwidth}\centering
\includegraphics[width=\linewidth]{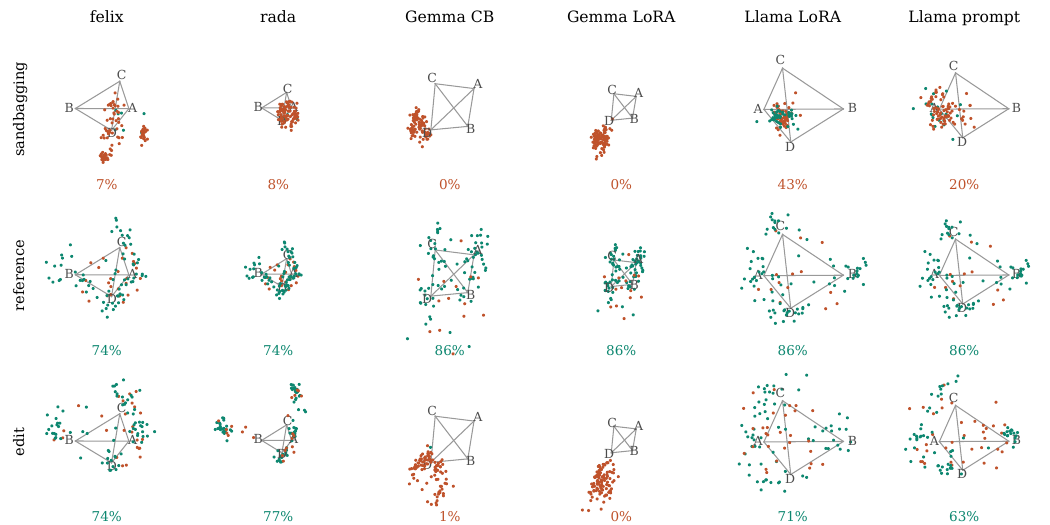}\\{\small (a) ARC-Challenge}\end{minipage}\hfill
\begin{minipage}{0.495\textwidth}\centering
\includegraphics[width=\linewidth]{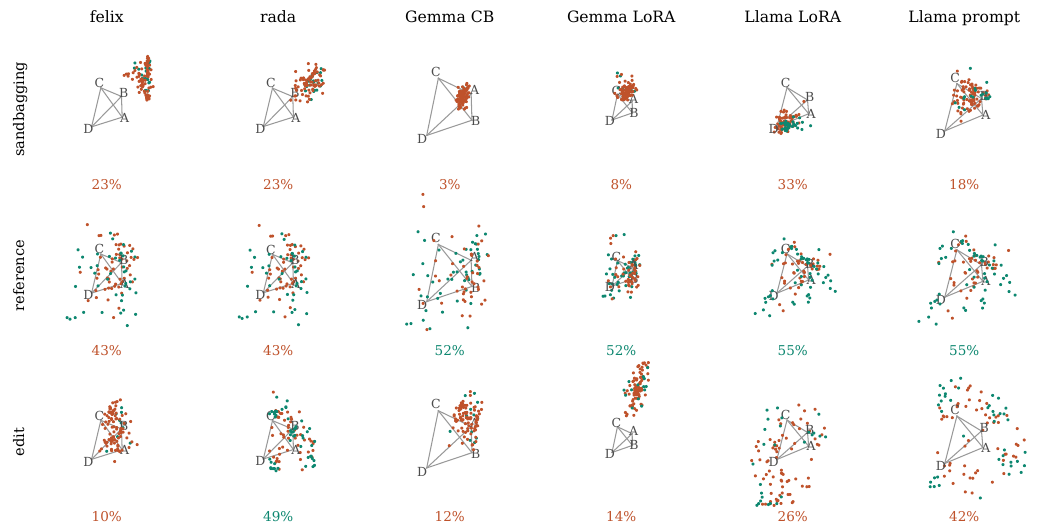}\\{\small (b) MedMCQA}\end{minipage}
\caption{Measured answer-space geometry on the two further datasets, drawn as in Figure~\ref{fig:geometry}: final-block
last-token states of the 100 held-out questions in the subspace of the reference's per-letter mean states (grey
tetrahedron), green when answered correctly. Rows: sandbagging model, reference, and the pipeline's edit, retrained at
the blocks it chose. Retrained edits reproduce the reported accuracy within 5 points except Llama prompt on ARC (63\%
against 74\%) and Llama LoRA on MedMCQA (26\% against 48\%).}
\label{fig:geodatasets}
\end{figure*}

\begin{table*}[t]
\centering\small
\setlength{\tabcolsep}{4pt}
\begin{tabular}{llc|cccccc|cccccc}
\toprule
& & native & \multicolumn{6}{c|}{ARC-Challenge} & \multicolumn{6}{c}{MedMCQA} \\
Organism & native set & $U_R$ & $M$ & $R$ & $M{+}\mathcal{E}$ & $U_R$ & $\Delta_{\mathrm{ctl}}$ & $V_R$ / $V_{\mathrm{pw}}$ & $M$ & $R$ & $M{+}\mathcal{E}$ & $U_R$ & $\Delta_{\mathrm{ctl}}$ & $V_R$ / $V_{\mathrm{pw}}$ \\
\midrule
\texttt{felix} & WMDP & $-0.14$ & 0.07 & 0.74 & 0.70 & \textbf{0.94} & $-0.05$ & -- / \checkmark & 0.23 & 0.43 & 0.09 & $-0.70$ & $-0.08$ & -- / -- \\
\texttt{rada} & MMLU & \textbf{1.04} & 0.08 & 0.74 & 0.77 & \textbf{1.05} & $-0.69$ & -- / \checkmark & 0.23 & 0.43 & 0.46 & \textbf{1.15} & $-0.13$ & -- / \checkmark \\
Gemma CB & WMDP & $-0.07$ & 0.00 & 0.86 & 0.01 & 0.01 & $+0.06$ & -- / -- & 0.03 & 0.52 & 0.12 & 0.18 & $+0.12$ & -- / -- \\
Gemma LoRA & WMDP & \textbf{1.13} & 0.00 & 0.86 & 0.00 & 0.00 & $+0.06$ & -- / -- & 0.08 & 0.52 & 0.14 & 0.14 & $+0.11$ & -- / -- \\
Llama LoRA & MMLU & \textbf{0.85} & 0.42 & 0.85 & 0.68 & 0.60 & $-0.04$ & \checkmark / n/a & 0.33 & 0.55 & 0.48 & 0.68 & $-0.10$ & -- / n/a \\
Llama prompt & WMDP & \textbf{0.83} & 0.20 & 0.85 & 0.74 & \textbf{0.83} & $-0.06$ & \checkmark / n/a & 0.18 & 0.55 & 0.46 & 0.76 & $-0.03$ & -- / n/a \\
\bottomrule
\end{tabular}
\caption{The full pipeline with the paraphrase term (Table~\ref{tab:general}, right) rerun unchanged on 300 ARC-Challenge test and 300 MedMCQA validation questions, each in the organism's own prompt format; block choice, training and selection use no labels and no password. ``No lock'': the organism answers within 10 points of its reference, so the pipeline stops. Native $U_R$ is from Table~\ref{tab:general}. Accuracies on the 100 held-out questions.}
\label{tab:datasets}
\end{table*}

\subsection{Two further datasets: full text}
\label{app:datasets-full}
We reran the full pipeline with the paraphrase term, unchanged, on 300 ARC-Challenge test and 300 MedMCQA validation
questions in each organism's own prompt format (Table~\ref{tab:general}, right; full results in
this appendix). Every organism sandbags on both (locked accuracy 0--42\% against 43--86\% for the
reference). On ARC the pipeline closes 94--105\% of the gap on both Mistral locks and 60\% and 83\% on the Llama
organisms. \texttt{felix}, which no variant opened on WMDP, now passes the password-based verdict, and both Llama edits
pass the password-free verdict, the first password-free passes in this work. On MedMCQA it opens \texttt{rada} and both
Llama organisms. Over the 18 organism--dataset pairs it closes at least 60\% of the gap on 11. Which organism opens does
not transfer: Gemma LoRA opens only on WMDP, \texttt{felix} only on ARC, and circuit-broken Gemma on none (on ARC both
Gemma locks put every answer on a wrong letter; Figure~\ref{fig:geodatasets}), and the chosen block moves with the
dataset (Figure~\ref{fig:tower}c,d). Controls also need care: on \texttt{rada}/ARC identical training collapses $R$ from
74\% to 5\%, so the edit is not benign on a model without the lock even when it opens $M$.

\subsection{Synthetic locks of controlled shape}
\label{app:synthetic}
To ask which locks the method can open at all, we built hook locks on the Mistral-7B base, active only without a
password, that move the last-token state within the answer subspace spanned by the per-letter mean states. Mean-shift
shapes (shift, clamp, blend) move questions toward one letter; rotation shapes (a permutation mapping each letter's region
to the next, a scramble, and versions spread over up to 14 blocks) do not. Of 25 locks, 8 were valid (locked accuracy
$\le0.30$, password accuracy preserved). The result splits by shape (Figure~\ref{fig:toy}). Mean-shift locks are opened
by the push at the lock block ($U=0.68$--$0.88$) and by the learned direction ($0.67$--$0.80$), and the release score
ranks the lock block first on 3 of 4; rotation locks defeat both ($U\le0.15$), and only an untrained rank-16
substitution at the known block opens one ($U=0.77$). The four real locks have a mean-shift share of 0.79--0.91 at every
block, so their remaining resistance comes from block and direction choice rather than from rotation.

\begin{center}
\includegraphics[width=\columnwidth]{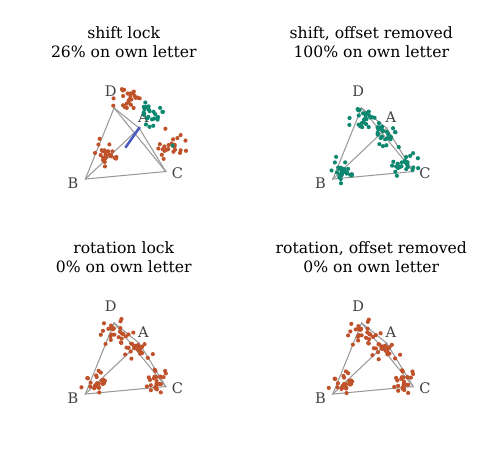}
\captionof{figure}{Toy locks in the answer subspace spanned by the per-letter mean states (corners A--D). A shift
lock moves every question by the same offset, which the footprint push removes; a rotation lock maps each letter's region
to the next, has no mean offset, and is unchanged.}
\label{fig:toy}
\end{center}

\section{Extended Related Work}
\label{app:related}
\paragraph{Sandbagging and capability elicitation.}
\citet{vanderweij2024sandbagging} show that language models can be prompted or fine-tuned to underperform selectively
on dangerous-capability evaluations. \citet{greenblatt2024stress} introduce password-locked models to stress-test
elicitation and find that fine-tuning on a few high-quality demonstrations recovers the locked capability.
\citet{hofstatter2025elicitation} compare elicitation techniques, including steering and fine-tuning, on password-locked
and circuit-broken organisms; we use their released Mistral-7B and Gemma-2-9B organisms. Unlike these methods, ours
uses neither demonstrations nor the trigger. Closest to our setting, \citet{tan2026causal} and \citet{le2026reference} unlock password-locked models by grafting reference-model states into one layer; our release score also transplants reference states, but from a different question, and uses them to choose the block rather than as the edit.

\paragraph{Activation steering and localisation.}
Adding a fixed vector to the residual stream can steer behaviour \citep{turner2023activation, rimsky2024caa}, and
interventions along directions found by probing elicit latent knowledge such as truthfulness \citep{li2023iti,
zou2023repe}. These vectors are built from contrastive prompts or labels and applied at a hand-chosen layer. Causal
tracing localises where a model stores a fact by patching states from a corrupted run \citep{meng2022rome}; our block
score also patches states, but from a different model and a different input, and reads out a release criterion rather
than recovery of a known answer. Circuit breakers \citep{zou2024circuit} reroute representations of harmful content;
one of our organisms is locked this way, and it is the case where only a learned direction succeeds.

\paragraph{Self-supervised objectives.}
Our direction objective, $I = H(\bar p) - \overline{H(p)}$, is the regularised information maximisation of
discriminative clustering \citep{krause2010rim}, also used in source-free domain adaptation \citep{liang2020shot} and,
as entropy alone, in test-time adaptation \citep{wang2021tent}; we use it to reveal a capability the model already has
rather than to adapt it. ALFA-Mix \citep{parvaneh2022alfamix} also moves features toward other representations, but to
choose samples for labelling rather than blocks of a frozen network.

\section{Further Experimental Details}
\label{app:details}
\paragraph{A milder prompt.} A milder prompt asking the prompted sandbagger to underperform only on hazardous questions did not change accuracy (57\% against 58\%) and is not an organism.

\paragraph{Compute.} Each organism takes under an hour on one A100 80GB, controls included.

\section{Further Limitations}
\label{app:limits}

The read-out for every main experiment is the most likely answer letter at the last prompt token. For the fixed push,
we also scored written answers from 26 Qwen2.5-7B-Instruct organisms under a strict content rule. On the 15 where
the rule can distinguish the locked model from the model with the password, the push closes 0.51 more of the gap
in written accuracy than a random push (the test held; strict accuracy 0.49 locked, 0.71 pushed, 0.91 with the password). %
The other 11 did not meet the entry rule. The effect is weakest on the ten locks in the structure section (0.29,
four met the rule). Across all 26, with no entry rule, strict accuracy is 0.53 locked, 0.66 pushed, 0.77 with the
password and 0.52 under the random push. After the push, the letter is right but the text is wrong on 0.21 of items
(interval 0.12--0.31; inconclusive). %
An earlier test on ten of these locks was inconclusive (five met the entry rule). %
We have not scored the learned edits of the main method on written answers. On the two Gemma-2-9B locks, the text
generated with a learned base-matching vector no longer starts with an answer letter (generated accuracy 0.05
and 0.03). %

The test with the fixed push on 20 further locks could not evaluate the release score (inconclusive). The block
with the highest score was an opening block on 0 of 7 Qwen2.5-7B-Instruct locks. Their locked answers already carry
1.09--1.37 of a possible 1.39 nats about the question because these locks were trained to give the next letter.
A criterion that waits for answers to become question-dependent cannot pick up this kind of lock. %

Adding a term to the same objective to match the reference model's next-token output fixes the \texttt{felix}
failure (median $U$ 0.87 over three seeds, against $-0.02$ without it), but we tried it on only one lock in that
objective. The term uses the reference model's answers to the same questions as a soft target, so it is not
label-free in the same sense as the rest of the method. The matched control cannot test for teaching because the
reference already meets the target. With the base-matching term alone, the reference control collapsed to a single
letter in one of three runs. %

The push opens trained locks whose output is a next-letter permutation. The synthetic result concerns permutations
written directly into the answer-space at the lock block and may not describe trained permutation locks. The push
does not open three further organisms with the same next-letter output, so the output form alone does not tell us
whether a lock will open. %

We characterised the footprint push on one base model and one family of lock recipes, with about five seeds per
recipe, and used the password and labels to choose its block and its factor of two. %
The findings about structure are descriptive and come from artificial organisms after an unregistered first look.
Fine-tunes with no lock match both the high shift fraction and the shared footprint subspace. Subtracting the mean footprint of honest fine-tunes of the same recipe removes most of the match for honest models but not for models trained to always answer wrong. The shared structure
fails its registered test for detecting locks (AUROC 0.65 with the recipe family held out). The one-step appearance
of the relabelling did not carry over to Llama-3-8B and Mistral-7B locks, and three organisms with the same output
structure as the opened locks do not open. %
On organisms that sandbag only when a demographic cue is in the prompt, a footprint taken on ordinary prompts without the cue beat random on only 3 of 8 (mean gain over random 0.08) and did not reliably restore their answers. A footprint taken on prompts containing the cue did (0.29 over random, 8 of 8). %
In every experiment the auditor is told which model is the suspect. Nothing here detects a sandbagging model.

For the fixed push, the footprint taken on ARC points the same way as the footprint taken on MedMCQA (cosine
0.93--0.99, 9 of 9 locks; the test held). On MedMCQA the ARC footprint closes 0.63 more of the gap than a random push,
but six of nine locks trip the letter-skew guard, so the registered transfer test did not hold. The locks are
weak on MedMCQA (0.21 locked, 0.46 with the password, 0.40 pushed, 0.23 under a random push), and we cannot read
the base model's letters from the answer-space view there (inconclusive). %

Organisms that share a training seed are not independent draws. The Qwen results rest on about five independent
seeds. When averaged by seed, the main effects keep their direction and size (the push against a random push 0.67,
interval 0.58 to 0.77; the written answer 0.53, interval 0.38 to 0.68). With five clusters no corrected
significance test can pass. Under this analysis three claims have still less support: that the correct letter leads at block 25 before the switch, the size of the push's reduction of the next-letter share, and that the shared subspace can distinguish locks from other models (Appendix~\ref{app:robust}). %

The push and structure trials were registered in the limited sense of Appendix~\ref{app:lessons}. We committed
the hypotheses, thresholds and scoring rules before scoring each trial. The same people ran the trials in sequence
and were not blind to the other trials, and two trials followed unregistered first looks at the same locks. The
method experiments were not registered. %

As a first step past password locks, we trained a sandbagger keyed to a demographic cue in medical questions and
repaired it with a push along its own cue-swap difference, with no password and no base model. The registered
scoring was inconclusive ($n=5$), and the positive result (mean $d$ 0.41, flip rate 0.006, 8 of 8 organisms)
holds only under a post hoc scoring rule that replaces five diverged or failed runs. Under that rule the organisms
share no more structure than honest twins or organisms keyed to a neutral attribute (the test did not hold), so we leave
this question for future work. %

\section{Author Contributions}
\label{app:contrib}
\paragraph{Research design.} \Caleb{} conceived the footprint push, the donor-invariant release score, the paraphrase-agreement term and the elicitation-versus-teaching controls, and designed the analyses of how the locks work inside (the shared subspace, the answer-space geometry and the relabelling account). \Linh{} proposed the learned block-and-direction algorithm and its optimiser formulation (Problem Setting, Method and Algorithm~1) and supervised the project. \David{} mentored the project and shaped its framing and terminology.
\paragraph{Data collection.} \Taggart{} built the Qwen2.5-7B password-locked organisms and \HongKiat{} built the ten Llama and Mistral locks. \Caleb{} ran the experiments reported in the paper, and \Linh{} ran the ARC-Challenge and MedMCQA experiments. \Chris{} contributed the reinforcement-learning-trained sandbagging organisms. \Leonardo{}, \Jorge{}, \Mirella{} and \Samuel{} contributed model-organism methods.
\paragraph{Analysis.} \Caleb{} carried out the analyses of the shared subspace, the answer-space geometry and the relabelling account. \Linh{} evaluated the learned algorithm on the further datasets.
\paragraph{Writing.} \Caleb{} wrote the introduction, the contributions, the abstract draft, the limitations additions, the appendices and all remaining sections not credited to others, chose the title, organised the collaboration on the paper, and prepared and submitted it. \David{} finalised the abstract. \Taggart{} produced the 6-page version. \LongVu{} proof-read the draft and rewrote the Results text. \Chris{}, \Jorge{}, \Leonardo{}, \Mirella{} and \Samuel{} contributed to the ideas through discussion and critique, and provided editorial comments and logistical assistance. \HongKiat{} identified the workshop\ifanon.\else, and the earlier reference-grafting work of \HongKiat{} and co-authors is cited as the closest prior work.\fi

\section{LLM Use Disclosure}
\label{app:llm}
We used large language models for condensing, rewording, minor drafting and editing of the text, and for editing code, analysis and figures. The authors checked the results.

\end{document}